\pdfoutput=1
\documentclass[10pt,twocolumn,letterpaper]{article}

\usepackage{arxiv_2col}

\usepackage{colortbl}
\usepackage{tabularx}
\usepackage{array}
\usepackage{microtype}
\providecommand{\hd}[2]{\begin{tabular}[c]{@{}c@{}}#1\\#2\end{tabular}}

\definecolor{linkblue}{rgb}{0.21,0.49,0.74}
\usepackage[breaklinks,colorlinks,allcolors=linkblue]{hyperref}

\title{Hi-AM: Efficient World-Action Modeling for Humanoid Loco-Manipulation}

\author{%
Zhaowei Lu$^{*}$ \quad Ziluo Ding$^{*\ddagger}$ \quad Xin Deng$^{*}$ \quad Ming Yang$^{*}$ \quad Weicong Liang \\
Siyu Chen \quad Fengchen Du \quad Jingming Wu \quad Hao Ji \quad Dongping Li \\
Yibo Peng \quad Rongkun Sun \quad Lulu Tang$^{\dagger}$ \quad Zhiyuan Xu$^{\ddagger}$ \quad Jian Tang$^{\dagger}$ \\[6pt]
{\normalsize Beijing Humanoid Robot Innovation Center} \\[3pt]
{\small $^{*}$\,Equal contribution \quad $^{\dagger}$\,Corresponding author \quad $^{\ddagger}$\,Project lead} \\[4pt]
{\small Project Page: \url{https://hi-am.github.io}}
}

\begin{document}
\maketitle

\begin{abstract}
World--action models (WAMs) guide robot control by jointly predicting visual dynamics and actions, but their large video-generation backbones limit real-time onboard deployment, and existing efficient WAMs may trade robustness for speed. We present \textbf{Hi-AM}, a compact WAM for humanoid loco-manipulation that rethinks how world dynamics are represented, modeled, and leveraged for action generation. Hi-AM predicts the future in the semantic feature space of a frozen visual encoder rather than in video-VAE latents, so that its backbone can focus on temporal dynamics. A deep, narrow DiT backbone models these dynamics, while a shallow, wide DDT head handles high-dimensional velocity prediction and is discarded at inference. Dual improved mean flows (iMF) enable single-pass future conditioning and few-step action generation, and action-centric visual token reweighting, supervised by the action loss alone, lets the action branch emphasize visual tokens relevant to the instruction and robot state. With \textbf{0.9B parameters} and no video-generation or embodied pretraining, Hi-AM achieves 68.1\% on the perturbed LIBERO-Plus benchmark with 2-step action denoising, outperforming the 6B Fast-WAM (53.8\%), compact WAMs (58.3\%, 25.3\%), and the 6B pretrained OpenWAM-$\alpha$ (67.7\%). It also outperforms compact WAMs on the SIMPLE humanoid benchmark and achieves 85\% and 70\% success across two real-world bipedal humanoid task suites with onboard inference. Furthermore, when paired with multi-source embodied pretraining and training-only spatial supervision, Hi-AM lifts LIBERO-Plus performance to 82.2\% at the same 0.9B footprint, showing that a compact WAM can retain strong scalability alongside efficiency.
\end{abstract}
\begin{figure}[t]
  \centering
  \includegraphics[width=0.98\linewidth]{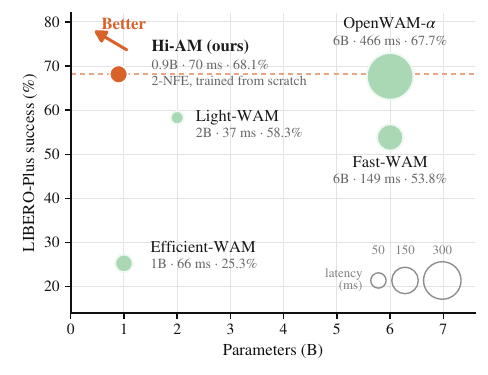}
  \caption{\textbf{Compact, fast, and robust at once.} Out-of-distribution success on LIBERO-Plus~\cite{fei2026liberoplus} versus active parameter count; bubble area indicates RTX~5090 inference latency. Even when trained from scratch, the 0.9B Hi-AM at 2-NFE (70.4\,ms) outperforms existing compact WAMs and the 6B Fast-WAM~\cite{fastwam}, and slightly surpasses the 6B OpenWAM-$\alpha$~\cite{wang2026openwam} (which uses large-scale egocentric human and robot pretraining) with $6.7\times$ fewer parameters and $6.6\times$ lower latency.}
  \label{fig:teaser}
\end{figure}

\section{Introduction}
\label{sec:intro}

Humanoid loco-manipulation requires robots to perceive dynamic surroundings, interpret task objectives, and generate precise actions while coordinating whole-body motion. These capabilities must operate under stringent computational and latency budgets, particularly for real-time onboard deployment. Recent vision--language--action (VLA) models~\cite{intelligence2025pi05,bjorck2025gr00t} have made substantial progress in robotic manipulation by directly mapping visual observations and language instructions to actions~\cite{zitkovich2023rt2}. However, direct observation-to-action mappings offer limited explicit modeling of how the physical environment evolves. World--action models (WAMs) extend this paradigm by jointly modeling future visual observations and robot actions, providing predictive conditioning for action generation during complex physical interactions~\cite{ye2026dreamzero,lu2026worldactionmodels}.

Despite this potential, deploying WAMs onboard humanoid platforms remains challenging due to their computational demands. Video-centric WAMs are typically initialized from multi-billion-parameter video-generation models and inherit their memory and latency footprint~\cite{ye2026dreamzero,zhou2026tau0wm}. Recent efforts reduce inference cost via step distillation~\cite{li2024t2vturbo,flashwam}, more compact video backbones~\cite{li2026efficientwam,lightwam}, or faster inference schedules~\cite{fastwam,zhao2026fasterwam}. Yet these approaches still rely on video-generation backbones and reconstruction-oriented latents, and their efficiency gains often come with noticeable degradation under distribution shift, as illustrated in \cref{fig:teaser}. Rather than compressing existing video-generation models, \textbf{we rethink how world dynamics are represented, modeled, and leveraged for action generation to build a compact WAM that remains both robust from scratch and scalable with embodied pretraining.}

Predicting future visual dynamics in pixel space or reconstruction-oriented VAE latents asks the generative backbone to learn both visual semantics and temporal evolution simultaneously. Yet effective control does not necessarily require photorealistic reconstruction: latent world models show that compact abstract predictions can support planning and control~\cite{hafner2020dreamer,assran2025vjepa2}, and frozen pretrained visual encoders provide transferable perceptual features for robot learning~\cite{nair2023r3m,wang2023manipulatebyseeing}. These findings motivate predicting future dynamics directly in the semantic feature space of a frozen pretrained encoder, allowing a compact generative backbone to concentrate its capacity on temporal dynamics rather than re-learning visual semantics. Moving to semantic feature spaces, however, raises two technical challenges: modeling high-dimensional feature velocities with diffusion or flow matching~\cite{lipman2023flowmatching} is computationally demanding and difficult to optimize in a narrow network, and rich visual representations alone do not indicate which spatial regions matter for a given instruction and robot state.

\begin{figure*}[t]
  \centering
  \includegraphics[width=\textwidth]{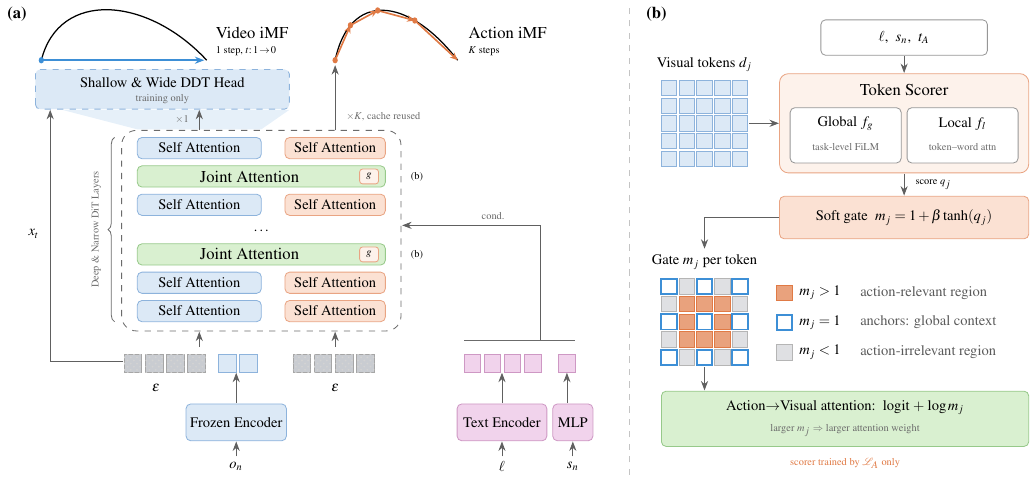}
  \caption{\textbf{Overview of Hi-AM.}
  (a)~The video branch (blue) predicts future latents in the feature space of a frozen encoder, with a deep, narrow DiT backbone and a shallow, wide DDT head used only during training. At inference, the backbone runs a single forward pass, and the action branch (orange) reuses its cached states over $K$ iMF steps via joint attention (green).
  (b)~Action-centric visual token reweighting: at each joint-attention layer ($g$), a scorer conditioned on the instruction $\ell$, proprioception $s_n$, and action flow time $t_A$ assigns each visual token a soft gate $m_j$ on its attention logit, trained by the action loss $\mathcal{L}_A$ alone; anchor tokens are fixed at $m_j=1$ to retain global context.}
  \label{fig:overview}
\end{figure*}

We introduce \textbf{Hi-AM}, a compact world--action model built upon these principles. As illustrated in \cref{fig:overview}a, the video branch decouples temporal dynamics modeling from high-dimensional velocity regression. Specifically, a deep, narrow DiT backbone~\cite{peebles2023dit} captures temporal dynamics in semantic space, while a shallow, wide DDT head~\cite{wang2025ddt} predicts the resulting visual velocities. Since the action branch conditions solely on cached backbone hidden states, the wide head is required only during training and can be discarded at deployment, yielding a compact 0.9B-parameter model for real-time control. Moreover, Hi-AM is agnostic to the choice of vision encoder and readily accommodates diverse frozen semantic representations.

To further improve world-to-action transfer and few-step inference, Hi-AM introduces two complementary mechanisms. First, action-centric visual token reweighting (\cref{fig:overview}b) employs a lightweight token scorer conditioned on the instruction, proprioception, and flow time to assign soft attention gates to visual tokens. Trained end-to-end solely through the action loss, the scorer emphasizes task-relevant visual evidence without explicit token-importance labels. Second, we train both branches with dual improved mean flows (iMF)~\cite{geng2025imf}: video iMF aligns a single forward pass of the video branch with the displacement toward a clean future latent, while action iMF integrates interval-average velocities to enable reliable action denoising in only a few steps. Building on these mechanisms, we further examine how Hi-AM scales with multi-source embodied pretraining and training-only spatial supervision without increasing deployment cost.

Across simulation and real-robot evaluations, Hi-AM combines efficiency, from-scratch robustness, and pretraining scalability. Trained from scratch with 0.9B active parameters and 2-step action denoising (70.4\,ms), Hi-AM reaches 68.1\% on LIBERO-Plus~\cite{fei2026liberoplus}, outperforming the 6B Fast-WAM~\cite{fastwam} (53.8\%), compact WAMs (Light-WAM~\cite{lightwam} 58.3\%, Efficient-WAM~\cite{li2026efficientwam} 25.3\%), and the 6B pretrained OpenWAM-$\alpha$~\cite{wang2026openwam} (67.7\%), while showing strong reliability on SIMPLE~\cite{wei2026simple} and across eight real-world bipedal humanoid tasks running onboard Jetson~Thor. When initialized from multi-source embodied pretraining at the same 0.9B parameter budget, Hi-AM further reaches 82.2\% on LIBERO-Plus and 81.4\% Clean-to-Clean, 42.5\% Clean-to-Randomized on RoboTwin~2.0~\cite{chen2025robotwin}. Our contributions are summarized as follows:

\begin{itemize}
    \item We introduce Hi-AM, a 0.9B world--action model that predicts temporal dynamics in a frozen semantic feature space via a deep, narrow DiT backbone and a training-only wide DDT velocity head.

    \item We propose action-centric visual token reweighting for selective world-to-action transfer, together with dual improved mean flows (iMF) that support single-pass future conditioning and accurate few-step action generation.

    \item We show empirically that Hi-AM delivers both strong from-scratch robustness (LIBERO~\cite{liu2023libero}, LIBERO-Plus, SIMPLE, and real-world humanoid tasks) and substantial scalability under multi-source embodied pretraining with training-only spatial supervision, without adding post-training or inference overhead.
\end{itemize}

\section{Related Work}
\label{sec:related}

\paragraph{Efficient world--action models.}
World--action models (WAMs) augment policy learning with future visual prediction~\cite{lu2026worldactionmodels}, either as a separate stage or pretraining signal~\cite{du2023unipi,wu2024gr1,cheang2024gr2,hu2025vpp,tian2025seer} or by jointly modeling future visual latents and actions~\cite{li2025uva,zhu2025uwm,ye2026dreamzero,zhou2026tau0wm,wang2026openwam}. Most build on multi-billion-parameter video diffusion backbones~\cite{wan2025} operating in video-VAE latents, which makes real-time inference costly. Efficient WAMs reduce this cost along three lines: step distillation into a few-step sampler~\cite{li2024t2vturbo,flashwam}, building on few-step generative models~\cite{song2023consistency,frans2025shortcut,geng2025meanflow,geng2025imf,prasad2024consistencypolicy,sheng2025mp1}; model and token reduction, which derives a compact video model from a large backbone~\cite{li2026efficientwam}, adapts a frozen compact one~\cite{lightwam}, or reduces visual tokens~\cite{xie2026sparsewam,rao2021dynamicvit,bolya2023tome,chen2024fastv,xu2025vlacache,yang2025efficientvla}; and reduced future prediction at inference, by skipping it~\cite{fastwam} or caching it across action denoising steps~\cite{zhao2026fasterwam}. These approaches generally start from a pretrained video-generation model and inherit its reconstruction-oriented latent space. Hi-AM instead predicts the future in a frozen semantic feature space, letting a compact DiT backbone focus on temporal dynamics.

\paragraph{Semantic latent spaces for world modeling.}
Latent world models show that effective control does not necessarily require pixel-level prediction~\cite{hafner2020dreamer,hansen2024tdmpc2}, and frozen pretrained features support both policy learning~\cite{nair2023r3m,wang2023manipulatebyseeing} and planning~\cite{zhou2024dinowm,assran2025vjepa2,murlabadia2026vjepa21}. In visual generation, after representation alignment~\cite{yu2025repa} brought pretrained features into diffusion training, representation autoencoders~\cite{zheng2025rae,singh2026raev2} replace VAE latents~\cite{rombach2022ldm,peebles2023dit} with frozen encoder features, adding a shallow, wide DDT head~\cite{wang2025ddt} to handle their high dimensionality; this recipe has been extended to world models~\cite{zhang2026raenwm,nilaksh2026semanticwm}. Recent policies bring semantic features into future prediction~\cite{lyu2026lda1b,chen2026lawam,wang2026stwam,jiang2026rewam,wang2026repwam,zheng2025flare,luo2026beingh07}, typically relying on multi-billion-parameter backbones or large-scale pretraining. Several also report that naively adopting such features degrades performance, and compensate by compressing them~\cite{wang2026openwam,jiang2026rewam} or pairing them with VAE latents~\cite{wang2026stwam}. Hi-AM instead uses semantic features as its sole prediction space at full dimensionality, pairing a deep, narrow DiT backbone with a training-only shallow, wide DDT head. This design keeps inference compact, performs effectively even from scratch without video pretraining, and scales further with embodied pretraining.

\paragraph{Humanoid loco-manipulation.}
Humanoid loco-manipulation requires coordinating locomotion, whole-body balance, and manipulation, and is commonly addressed hierarchically. At the low level, a learned whole-body controller tracks commands from teleoperation or a high-level policy~\cite{cheng2024exbody,fu2024humanplus,he2024omnih2o,ze2025twist,ben2025homie}. At the high level, imitation policies~\cite{fu2024humanplus} and humanoid foundation models~\cite{bjorck2025gr00t} learn visuomotor skills on top of such controllers, and SIMPLE~\cite{wei2026simple} provides a simulation benchmark for evaluating them on whole-body loco-manipulation tasks. In this setting, humanoid demonstrations are costly to collect and policies must run within onboard compute limits, requiring generalization from limited data under tight size and latency budgets. Large WAMs often exceed these limits, whereas existing compact WAMs tend to lose robustness under distribution shift. Hi-AM addresses this trade-off with onboard-ready efficiency while preserving OOD robustness.

\section{Method}
\label{sec:method}

Given the current observation $o_n$, proprioception $s_n$, and a language instruction $\ell$, a world--action model predicts an action chunk $A_n=(a_n,\ldots,a_{n+H-1})$ together with future observations $O_n=(o_{n+\tau_1},\ldots,o_{n+\tau_F})$, $0\le\tau_1\le\ldots\le\tau_F\le H$, over the same horizon, \ie, $\pi_\theta(O_n,A_n\mid o_n,s_n,\ell)$. We index environment time by $n$ and flow time by $t,r\in[0,1]$, with clean data at $t=0$ and noise at $t=1$.

Since only $A_n$ is executed, future prediction in Hi-AM serves as conditioning for action generation rather than as a pixel-rendering target. As shown in \cref{fig:overview}, Hi-AM consists of a video branch, which predicts future visual latents, and an action branch, which generates $A_n$ conditioned on cached hidden states of the video branch. We present the semantic latent architecture in \cref{sec:representation}, dual improved mean flows in \cref{sec:dual-imf}, action-centric visual token reweighting in \cref{sec:scoring}, and embodied pretraining with spatial supervision in \cref{sec:pretrain-method}.

\subsection{Semantic latent world--action model}
\label{sec:representation}

\paragraph{Semantic visual representation.}
Hi-AM predicts future visual dynamics in the feature space of a frozen pretrained visual encoder $\mathcal{E}$, which maps each camera image to patch tokens $z\in\mathbb{R}^{P\times C}$. Concatenating multi-view tokens into observed latents $z_n=\mathcal{E}(o_n)$ and future latents $Z_n=\mathcal{E}(O_n)$, the video branch models $p(Z_n \mid z_n, \ell, s_n)$ without a pixel decoder. Unlike reconstruction-oriented video-VAE latents, the features of $\mathcal{E}$ are already semantically structured, allowing a compact backbone to concentrate on temporal dynamics rather than re-learning visual semantics. Following RAE~\cite{zheng2025rae,singh2026raev2}, we construct normalized multi-layer latents (\cref{sec:suppl-repr}) using DINOv3~\cite{simeoni2025dinov3} by default, while noting that the formulation is encoder-agnostic and transfers directly to V-JEPA~2.1~\cite{murlabadia2026vjepa21} (\cref{tab:ablation-repr}).

\paragraph{Training-only wide velocity head.}
Because semantic features carry a substantially larger channel dimension $C$ than VAE latents, directly regressing high-dimensional velocities through a narrow backbone degrades optimization~\cite{zheng2025rae}. Building on the decoupled DiT design of DDT and RAE~\cite{wang2025ddt,zheng2025rae}, the video branch pairs a deep, narrow DiT backbone for temporal modeling with a shallow, wide DDT velocity head modulated token-wise by the backbone hidden states (\cref{fig:overview}a). Crucially, in a WAM the action branch conditions on the backbone hidden states rather than on the head output; the wide head therefore serves solely as a training-time pathway and is discarded at inference, leaving deployment cost governed by the narrow backbone alone. The action branch is a narrower DiT with a linear velocity head, and both branches condition on the instruction $\ell$ and proprioception $s_n$.

\paragraph{World--action joint attention.}
Following sparse cross-expert conditioning~\cite{zhao2026fasterwam}, action queries attend jointly to action tokens and to aggregated video keys and values at selected layers (\cref{fig:overview}a). Because attention is one-directional (video tokens attend only to visual tokens), these keys and values are independent of the action noise level and are computed in a single forward pass per control cycle, then cached as $\mathcal{C}_n$ across all action denoising steps. Action generation thus hinges on two factors addressed next: the future information encoded into $\mathcal{C}_n$ in a single pass (\cref{sec:dual-imf}), and how the action branch weights cached visual tokens (\cref{sec:scoring}).

\subsection{Dual improved mean flows}
\label{sec:dual-imf}

\paragraph{Preliminaries.}
Let $x$ denote the clean target of a branch ($Z_n$ or $A_n$), $\epsilon\sim\mathcal{N}(0,I)$, and $x_t=(1-t)x+t\epsilon$. Flow matching~\cite{lipman2023flowmatching} learns the instantaneous velocity $v(x_t,t)=\mathbb{E}[\epsilon-x\mid x_t]$. MeanFlow~\cite{geng2025meanflow} instead learns the average velocity over an interval $[r,t]$ of the flow trajectory, $u(x_t,t,r)=\tfrac{1}{t-r}\int_r^t v(x_\tau,\tau)\,d\tau$, so that $x_r=x_t-(t-r)\,u(x_t,t,r)$ can be obtained in a single evaluation. We train both branches with the improved MeanFlow (iMF) objective~\cite{geng2025imf}, which reduces to standard flow matching on the diagonal $r=t$; the loss formulation and $(t,r)$ interval sampling are detailed in \cref{sec:suppl-imf}. While we adopt the iMF objective itself without modification, applying it asymmetrically to both branches plays two complementary roles in Hi-AM: supervising the single forward pass of the video branch that conditions action generation, and enabling accurate few-step action denoising.

\begin{figure}[t]
  \centering
  \includegraphics[width=\linewidth]{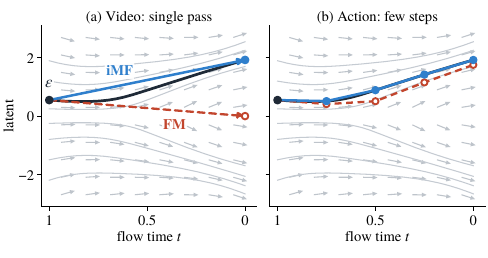}
  \caption{\textbf{Flow matching vs.\ iMF on an ideal denoising trajectory.} Marginal velocity field of a flow from noise ($t=1$) to a bimodal target ($t=0$); the dark curve is the trajectory from a noise sample $\epsilon$ to its clean sample. (a)~Video branch, single pass: the flow-matching velocity extrapolates along the tangent and reaches the mean of the two modes, whereas the iMF average velocity reaches the trajectory endpoint. (b)~Action branch, few steps: tangent steps of flow matching deviate from the trajectory, whereas interval-average steps of iMF remain on it.}
  \label{fig:vfield}
  \vspace{-5pt}
\end{figure}

\paragraph{Video iMF: single-pass future conditioning.}
The action branch conditions on the cache $\mathcal{C}_n$, obtained from one forward pass of the video backbone at pure noise, \ie, $x_1=\epsilon$ and $t=1$. Unlike iterative video generation, this pass is not followed by subsequent video denoising steps, so its predicted direction is the sole future conditioning supplied to the action branch. At $t=1$, the noisy input to the DDT head carries no target information, so the predicted direction is governed by the backbone hidden states encoded in $\mathcal{C}_n$. Flow matching and iMF supervise this pass differently:
\begin{equation}
v(\epsilon,1)=\epsilon-\mathbb{E}\bigl[Z_n\mid c\bigr],\qquad
u(\epsilon,1,0)=\epsilon-\hat{Z}_n(\epsilon),
\label{eq:video-target}
\end{equation}
where $c=(z_n,\ell,s_n)$ and $\hat{Z}_n(\epsilon)$ is the endpoint at $t=0$ of the denoising trajectory starting from $\epsilon$. Flow matching supervises the instantaneous velocity at the starting point, which points toward the conditional mean of plausible futures. In multi-step sampling, subsequent evaluations correct this local direction as the trajectory curves; in a single pass, no such refinement occurs. iMF instead supervises the average velocity over $[0,1]$, accounting for trajectory curvature and pointing from $\epsilon$ directly toward a clean future endpoint (\cref{fig:vfield}a). Explicitly supervising the full interval $(t,r)=(1,0)$ aligns the single-pass video representation with how $\mathcal{C}_n$ is queried at inference.

\paragraph{Action iMF: few-step denoising.}
The latency of the action branch scales linearly with the number of denoising steps $K$ (number of function evaluations, NFE), whereas under standard flow matching a small $K$ tends to incur substantial discretization error (\cref{fig:vfield}b). Starting from $A^{(0)}\sim\mathcal{N}(0,I)$, the action branch instead integrates interval-average velocities along a shifted time schedule $1=t_0>\ldots>t_K=0$,
\begin{equation}
A^{(k+1)}=A^{(k)}-(t_k-t_{k+1})\,u^A_\theta\bigl(A^{(k)},t_k,t_{k+1};\,\mathcal{C}_n\bigr),
\label{eq:action-update}
\end{equation}
and outputs $A_n=A^{(K)}$. Because each update traverses the average velocity over $[t_{k+1}, t_k]$ rather than extrapolating along a local tangent, discretization error remains small even for a small step count $K$ (exact shifted schedules are given in \cref{sec:suppl-imf}). Since $\mathcal{C}_n$ is cached once and reused across all $K$ evaluations, a control cycle requires one pass of the video backbone and $K$ passes of the action branch. Empirically (\cref{sec:pretrain-exp}), this formulation supports reducing action denoising from $K=4$ to $K=2$ steps without degrading performance, and even yields slight gains across most pretrained benchmarks while reducing inference latency.

\paragraph{Joint training.}
Both branches are optimized jointly via $\mathcal{L}=\mathcal{L}_A+\mathcal{L}_V$, where $\mathcal{L}_A$ and $\mathcal{L}_V$ denote the iMF losses of the action and video branches and $\mathcal{L}_V$ is adaptively re-weighted (\cref{sec:suppl-imf}). Because gradients from $\mathcal{L}_A$ flow through $\mathcal{C}_n$ into the video backbone, the visual representations are shaped jointly for future dynamics prediction and downstream control.

\subsection{Action-centric visual token reweighting}
\label{sec:scoring}

$\mathcal{C}_n$ contains the tokens of all camera views and frames, whereas only a subset is directly relevant to a given instruction and motion phase, and token-level relevance annotations are unavailable. With unconstrained attention over all tokens, the action branch may exploit visual cues that correlate with demonstrated actions in the training scenes but are not causally tied to the task, such as background textures or lighting~\cite{dehaan2019causal}; such spurious correlations degrade under distribution shift. Token pruning and merging~\cite{rao2021dynamicvit,bolya2023tome,chen2024fastv,li2025cogvla} make irreversible discarding decisions that can be nearly lossless in distribution while degrading substantially under perturbation~\cite{xie2026sparsewam}. We instead retain all tokens and learn a continuous per-token weight for action-to-visual attention using a lightweight token scorer at each joint-attention layer, conditioned on the instruction and robot state and trained solely by $\mathcal{L}_A$.

\paragraph{State-conditioned score.}
The token scorer (\cref{fig:overview}b) estimates the relevance of each visual token to the current instruction and robot state. The score $q_j$ of token $j$ combines a \emph{global path} $f_g$, which modulates each token with task-level context, and a \emph{local path} $f_l$, which matches each token against individual instruction tokens:
\begin{equation}
q_j=f_g\bigl(d_j\odot(1{+}\gamma)+\eta\bigr)+f_l\bigl([d_j;c_j;d_j{\odot}c_j;b_j;h]\bigr).
\label{eq:score}
\end{equation}
Here $d_j$ is a learned descriptor of token $j$, and $h=[W_s s_n;\,W_t\phi(t_A)]$ encodes proprioception and the action flow time $t_A$. In the global path, $(\gamma,\eta)=W_f[W_\ell\bar{e}_\ell;\,h]$ is a FiLM modulation~\cite{perez2018film} computed from the pooled instruction embedding $\bar{e}_\ell$ and $h$. In the local path, $c_j$ is a language vector retrieved via cross-attention from $d_j$ to the instruction tokens, and $b_j\in\{0,1\}$ indicates whether token $j$ belongs to the observed frame.

\paragraph{Visual token reweighting.}
The score is mapped to a soft gate $m_j$ that rescales the action branch's attention to visual token $j$ (\cref{fig:overview}b, bottom):
\begin{equation}
\begin{gathered}
m_j=1+\beta\tanh(q_j), \\
\alpha_{ij}
 =\frac{m_j\exp\bigl(Q_iK_j^\top/\sqrt{d_h}\bigr)}
       {\sum_{k\in\mathcal{V}\cup\mathcal{A}}m_k\exp\bigl(Q_iK_k^\top/\sqrt{d_h}\bigr)},
\end{gathered}
\label{eq:gating}
\end{equation}
where $\alpha_{ij}$ is the attention weight from action query $Q_i$ to key $K_j$, $d_h$ is the key dimension, $\beta\in(0,1)$ is fixed, and $m_k\equiv 1$ for action keys $k\in\mathcal{A}$. Equivalently, $\log m_j$ is added to the attention logits of the visual keys $\mathcal{V}$. Tokens with $m_j>1$ are up-weighted and those with $m_j<1$ are down-weighted. Unlike hard pruning, every token retains a bounded weight in $(1-\beta, 1+\beta)$, keeping gradients active across all tokens so the scorer can be learned from action supervision alone. The output projections of the scorer are zero-initialized so training begins from uniform weights ($m_j=1$). A fixed, spatially uniform subset of tokens in each frame is designated as \emph{anchor tokens} with $m_j\equiv 1$ to preserve global scene context independently of the learned scores. Since the gate depends on $t_A$, it is recomputed at each action step of \cref{eq:action-update}, while $\mathcal{C}_n$ remains shared across steps.

\subsection{Embodied pretraining with spatial supervision}
\label{sec:pretrain-method}

To examine whether our 0.9B backbone scales across diverse embodiments, we follow the multi-embodiment pretraining pipeline and unified masked action--proprioception interface of OpenWAM~\cite{wang2026openwam}, augmenting the world--action objective $\mathcal{L}_{\text{WA}}$ with training-only spatial auxiliary supervision from native geometric annotations and a frozen Depth Anything~3 teacher~\cite{lin2025depthanything3}:
\begin{equation}
\begin{gathered}
\mathcal{L}_{\text{pre}}
 = \mathcal{L}_{\text{WA}} + \sum_{j \in \mathcal{J}} \lambda_j\,\mathcal{L}_j^{\text{sp}}, \\
\mathcal{L}_j^{\text{sp}}
 = \frac{\sum_{i} m_{ij}\,w_{ij}\,\ell_{ij}}
        {\max\!\left(\sum_{i} m_{ij}\,w_{ij},\; N_{\min, j}\right)},
\end{gathered}
\label{eq:pretrain-loss}
\end{equation}
where $m_{ij}\in\{0,1\}$ masks unavailable or uncalibrated labels, $w_{ij}$ weights annotation confidence, and $N_{\min,j}$ stabilizes batch normalization across task families $\mathcal{J}$ spanning scene geometry (depth, 2D grounding, and 3D tool-center-point localization) and interaction geometry (future relative motion, contact, and inter-arm spatial relations). All auxiliary heads attach externally to current-frame cached features through a scheduled stop-gradient gate that anneals to $0$ and are discarded alongside the depth teacher upon checkpoint export, leaving post-training and deployment unchanged at 0.9B parameters (\cref{sec:suppl-pretrain}).
\begin{table*}[t]
\centering
\footnotesize
\setlength{\tabcolsep}{3pt}
\begin{tabularx}{\textwidth}{l*{4}{>{\centering\arraybackslash}X}c*{2}{>{\centering\arraybackslash}X}}
\toprule
Method & BendPick & Handover & Mobile P\&P & Grasp & XMoveBendPick & XMovePick & Total \\
\midrule
GR00T N1.6~\cite{nvidia2025gr00tn16}$^\dagger$ & 3\,/\,7\,/\,3 & 4\,/\,3\,/\,3 & 5\,/\,6\,/\,2 & 7\,/\,8\,/\,7 & 6\,/\,6\,/\,8 & 6\,/\,3\,/\,1 & 88\,/\,180 \\
$\pi_{0.5}$~\cite{intelligence2025pi05}$^\dagger$ & 0\,/\,0\,/\,0 & 5\,/\,7\,/\,6 & 7\,/\,6\,/\,6 & 7\,/\,8\,/\,5 & 10\,/\,9\,/\,5 & 6\,/\,2\,/\,3 & 92\,/\,180 \\
\midrule
Efficient-WAM~\cite{li2026efficientwam} & 10\,/\,10\,/\,10 & 5\,/\,7\,/\,5 & 2\,/\,4\,/\,4 & 7\,/\,8\,/\,6 & 0\,/\,0\,/\,1 & 5\,/\,5\,/\,6 & 95\,/\,180 \\
Light-WAM~\cite{lightwam} & 0\,/\,1\,/\,0 & 0\,/\,1\,/\,1 & 1\,/\,1\,/\,0 & 5\,/\,8\,/\,4 & 2\,/\,1\,/\,0 & 0\,/\,1\,/\,1 & 27\,/\,180 \\
\rowcolor{black!6}
Hi-AM (ours) & 10\,/\,10\,/\,10 & 7\,/\,6\,/\,7 & 4\,/\,5\,/\,4 & 9\,/\,8\,/\,7 & 4\,/\,2\,/\,3 & 7\,/\,5\,/\,4 & \textbf{112\,/\,180} \\
\bottomrule
\end{tabularx}
\caption{\textbf{Humanoid loco-manipulation on SIMPLE~\cite{wei2026simple}.} Each cell reports the number of successes out of 10 trials under each of three randomization settings; \emph{Total} sums all 18 cells. $^\dagger$Results taken from the public SIMPLE leaderboard. All other methods are trained and evaluated under the same setting as Hi-AM.}
\label{tab:simple}
\end{table*}

\section{Experiments}
\label{sec:experiments}

We evaluate Hi-AM across humanoid loco-manipulation, both in simulation (\cref{sec:humanoid-sim}) and on a physical bipedal robot (\cref{sec:real}), as well as single-arm and bimanual manipulation benchmarks with an emphasis on out-of-distribution (OOD) robustness (\cref{sec:manip}) and scaling under embodied pretraining and few-step denoising (\cref{sec:pretrain-exp}). We then examine inference efficiency (\cref{sec:efficiency}) and ablate the world representation and key architectural components (\cref{sec:ablation}).

\subsection{Experimental Setup}
\label{sec:setup}

\paragraph{Benchmarks.}
We evaluate on four simulation benchmarks and a real humanoid platform. SIMPLE~\cite{wei2026simple} targets humanoid whole-body loco-manipulation; we evaluate six tasks spanning stationary grasping, walking, bending, and picking. LIBERO~\cite{liu2023libero} is a standard tabletop manipulation benchmark with four task suites used to compare against published WAMs. LIBERO-Plus~\cite{fei2026liberoplus} perturbs LIBERO along seven axes (object layout, camera viewpoint, robot initial state, language instruction, lighting, background texture, and sensor noise) and serves as our primary measure of single-arm OOD robustness. RoboTwin~2.0~\cite{chen2025robotwin} covers 50 bimanual manipulation tasks under Clean-to-Clean (C2C) and Clean-to-Randomized (C2R) settings, which we use to evaluate pretraining scaling. We further evaluate eight real-world tasks across two low-level control regimes on a full-size bipedal humanoid (\cref{sec:real}).

\paragraph{Baselines.}
To evaluate efficiency alongside robustness, we compare against efficient WAMs spanning the three paradigms reviewed in \cref{sec:related}, grouped by model scale. \emph{Large} WAMs retain a multi-billion-parameter video-generation backbone while accelerating inference: Fast-WAM~\cite{fastwam} skips future generation at test time, and Flash-WAM~\cite{flashwam} distills a pretrained WAM into a single-step sampler. \emph{Compact} WAMs reduce the model itself: Efficient-WAM~\cite{li2026efficientwam} derives a compact video model from a 5B backbone, and Light-WAM~\cite{lightwam} adapts a frozen 1.3B video model with lightweight modules. We also include OpenWAM-$\alpha$~\cite{wang2026openwam}, a 6B model built on a 5B video-generation backbone with $\sim$6{,}400 hours of egocentric human and robot pretraining, as a strong large-scale reference without an efficiency constraint. On the humanoid tasks, we additionally include large pretrained VLAs~\cite{nvidia2025gr00tn16,intelligence2025pi05} for reference. All WAM baselines are evaluated under a common protocol, except Flash-WAM, whose LIBERO score is taken from its original paper.

\paragraph{Implementation.}
Hi-AM uses a frozen DINOv3-L encoder~\cite{simeoni2025dinov3} and has 0.9B active parameters at deployment. In the from-scratch comparisons (\cref{tab:simple,tab:main,tab:real,tab:real-locomanip}), both the video and action branches are initialized randomly and trained per benchmark without video-generation or embodied pretraining. For the pretrained evaluations in \cref{sec:pretrain-exp}, we train the Hi-AM backbone with the multi-source objective in \cref{sec:pretrain-method} on four public robot manipulation datasets (AgiBotWorld-Beta~\cite{agibot2025colosseo}, InternData-A1~\cite{tian2025interndataa1}, RoboCOIN~\cite{wu2025robocoin}, and OXE-DROID~\cite{khazatsky2024droid}, without human video; \cref{sec:suppl-pretrain-data}) before downstream post-training. At inference, the action branch predicts chunks of $H=32$ actions over the single-pass video cache using $K=4$ denoising steps by default, while $K=2$ is additionally evaluated in \cref{sec:pretrain-exp}. Latency is measured as the wall-clock duration of one control cycle on a single NVIDIA RTX~5090 GPU at batch size 1 in eager PyTorch under a matched protocol across methods. Real-world evaluations run entirely onboard the robot's NVIDIA Jetson~Thor. Full training hyperparameters, evaluation episode counts, and architectural details are provided in \cref{sec:suppl-training,sec:suppl-pretrain,sec:suppl-arch}.

\subsection{Simulation Benchmarks}
\label{sec:sim}

\subsubsection{Humanoid Benchmark}
\label{sec:humanoid-sim}

\cref{tab:simple} reports results on six SIMPLE tasks, each evaluated across three randomization settings with 10 trials per setting. The compact WAMs Efficient-WAM and Light-WAM are trained and evaluated under the same protocol as Hi-AM, while the results of the pretrained VLAs GR00T~N1.6 and $\pi_{0.5}$ are taken from the public leaderboard.

Hi-AM attains the highest overall success rate at 112 of 180 trials (62.2\%). Among compact WAMs trained under the same protocol, it exceeds Efficient-WAM (52.8\%) and Light-WAM (15.0\%) overall and matches or surpasses both on every task. The margin is particularly pronounced on XMoveBendPick, which combines lateral walking, torso bending, and picking: Hi-AM succeeds in 9 of 30 trials, compared with 1 and 3 for the two compact WAM baselines. Hi-AM also outperforms the two pretrained VLAs overall (51.1\% for $\pi_{0.5}$ and 48.9\% for GR00T~N1.6) without embodied pretraining. Performance differs by task structure: Hi-AM is markedly more reliable on BendPick (30/30, where $\pi_{0.5}$ does not succeed), whereas the pretrained VLAs remain stronger on Mobile P\&P and XMoveBendPick, which involve longer-distance locomotion. This contrast suggests that large-scale embodied pretraining can complement compact world--action modeling; we investigate this scaling behavior systematically on manipulation benchmarks in \cref{sec:pretrain-exp} while keeping SIMPLE from-scratch here for a controlled comparison against compact WAMs.

\subsubsection{Manipulation Benchmark}
\label{sec:manip}

\begin{table}[t]
\centering
\footnotesize
\setlength{\tabcolsep}{1.7pt}
\begin{tabularx}{\columnwidth}{Xcccccc}
\toprule
 & Video & Params & Latency & \multicolumn{3}{c}{LIBERO success (\%)} \\
\cmidrule(lr){5-7}
Method & Pretrain & (B)\,$\downarrow$ & (ms)\,$\downarrow$ & Orig.\,$\uparrow$ & Plus\,$\uparrow$ & Drop\,$\downarrow$ \\
\midrule
\multicolumn{7}{l}{\emph{Large WAMs}} \\
Flash-WAM~\cite{flashwam} & \checkmark & 5 & 98.88 & 95.10 & -- & -- \\
Fast-WAM~\cite{fastwam} & \checkmark & 6 & 148.52 & \underline{96.45} & 53.82 & 42.63 \\
OpenWAM-$\alpha$~\cite{wang2026openwam} & \checkmark\rlap{$^\dagger$} & 6 & 465.75 & \textbf{99.10} & \underline{67.67} & \underline{31.43} \\
\midrule
\multicolumn{7}{l}{\emph{Compact WAMs}} \\
Efficient-WAM~\cite{li2026efficientwam} & \checkmark & \underline{1} & \underline{66.17} & 90.90 & 25.28 & 65.62 \\
Light-WAM~\cite{lightwam} & \checkmark & 2 & \textbf{36.69} & 95.45 & 58.30 & 37.15 \\
\rowcolor{black!6}
Hi-AM (ours) & none & \textbf{0.9} & 95.78 & 94.10 & \textbf{68.52} & \textbf{25.58} \\
\bottomrule
\end{tabularx}
\caption{\textbf{Comparison with WAMs on LIBERO and LIBERO-Plus.} \emph{Video Pretrain}: initialized from a pretrained video-generation model ($^\dagger$plus egocentric human and robot pretraining). \emph{Orig.}/\emph{Plus}: success rates on LIBERO/LIBERO-Plus; \emph{Drop}: absolute difference in percentage points. Latency is measured on an RTX~5090 in eager PyTorch. Best in \textbf{bold}, second best \underline{underlined}.}
\label{tab:main}
\end{table}

We next compare from-scratch Hi-AM against published WAMs on tabletop manipulation (\cref{tab:main}). On the standard LIBERO suites, where recent models operate near saturation, Hi-AM reaches 94.10\%, remaining competitive with compact video-pretrained baselines. Under distribution shift, the separation becomes pronounced: on LIBERO-Plus, Hi-AM attains 68.52\%, outperforming Fast-WAM (53.82\%) by over 14 percentage points and the compact baselines Light-WAM (58.30\%) and Efficient-WAM (25.28\%) by roughly 10 and 43 percentage points, respectively.

Notably, from-scratch Hi-AM surpasses the 6B pretrained OpenWAM-$\alpha$ (67.67\%) on LIBERO-Plus while using $6.7\times$ fewer parameters and $4.9\times$ lower latency (95.78\,ms vs.\ 465.75\,ms), despite OpenWAM-$\alpha$ relying on both video-generation and large-scale egocentric human and robot pretraining~\cite{wang2026openwam}.

The \emph{Drop} column makes this robustness explicit: from LIBERO to LIBERO-Plus, Hi-AM degrades by 25.58 points, smaller than all compared models including OpenWAM-$\alpha$ (31.43), whereas the other compact WAMs lose 37.15 and 65.62 points. This contrast reflects how compactness is achieved. Methods distilled, transferred, or adapted from large video-generation models inherit reconstruction-oriented latent spaces and tend to retain in-distribution accuracy more easily than out-of-distribution robustness under compression. Designing a compact backbone directly around a frozen semantic prediction space enables Hi-AM to maintain strong generalization even without pretraining (\cref{sec:abl-repr}).

\begin{table*}[t]
\centering
\footnotesize
\setlength{\tabcolsep}{4pt}
\begin{tabularx}{\textwidth}{l*{7}{>{\centering\arraybackslash}X}}
\toprule
 & Action & \multicolumn{3}{c}{LIBERO (\%)} & \multicolumn{3}{c}{RoboTwin 2.0 (\%)} \\
\cmidrule(lr){3-5}\cmidrule(lr){6-8}
Training Regime & Steps & Orig.\,$\uparrow$ & Plus\,$\uparrow$ & Drop\,$\downarrow$ & C2C\,$\uparrow$ & C2R\,$\uparrow$ & Avg.\,$\uparrow$ \\
\midrule
From Scratch & 4-NFE & 94.10 & 68.52 & 25.58 & 75.00 & 8.10 & 41.55 \\
From Scratch & 2-NFE & 94.15 & 68.14 & 26.01 & 75.40 & 8.00 & 41.70 \\
\midrule
\rowcolor{black!6}
+ Embodied Pretraining & 4-NFE & 97.80 & 81.99 & \textbf{15.81} & \textbf{82.20} & 40.00 & 61.10 \\
\rowcolor{black!6}
+ Embodied Pretraining & 2-NFE & \textbf{98.05} & \textbf{82.16} & 15.89 & 81.40 & \textbf{42.50} & \textbf{61.95} \\
\midrule
\emph{Pretraining Gain ($\Delta$, 4-NFE)} & -- & \emph{+3.70} & \emph{+13.47} & \emph{$-$9.77} & \emph{+7.20} & \emph{+31.90} & \emph{+19.55} \\
\emph{Pretraining Gain ($\Delta$, 2-NFE)} & -- & \emph{+3.90} & \emph{+14.02} & \emph{$-$10.12} & \emph{+6.00} & \emph{+34.50} & \emph{+20.25} \\
\bottomrule
\end{tabularx}
\caption{\textbf{Effect of embodied pretraining and 2-NFE vs.\ 4-NFE action denoising across four benchmarks.} All rows share the same 0.9B active deployment architecture. \emph{From Scratch} trains the world--action backbone per benchmark; \emph{+ Embodied Pretraining} initializes from our four-source robot pretraining with training-only spatial supervision (\cref{sec:pretrain-method}) before downstream post-training. \emph{Drop} denotes LIBERO minus LIBERO-Plus in percentage points; \emph{Avg.} averages RoboTwin~2.0 C2C and C2R; $\Delta$ rows report pretraining gains in percentage points; NFE denotes action denoising steps.}
\label{tab:pretrain}
\end{table*}

\subsubsection{Embodied Pretraining and Few-Step Scaling}
\label{sec:pretrain-exp}

\cref{tab:pretrain} evaluates four-source robot pretraining (\cref{sec:pretrain-method}) and few-step action denoising (4-NFE vs.\ 2-NFE) across LIBERO, LIBERO-Plus, and 50-task RoboTwin~2.0 at the same 0.9B deployment footprint.

\paragraph{Pretraining scalability.}
Without adding inference parameters or latency, embodied pretraining yields consistent gains across all benchmarks, especially under distribution shift. At 2-NFE, LIBERO-Plus rises by 14.02 points to 82.16\% (cutting the in-to-OOD drop from 26.01 to 15.89 points), LIBERO reaches 98.05\%, and RoboTwin~2.0 C2R increases more than fivefold from 8.00\% to 42.50\% (lifting average success from 41.70\% to 61.95\%); 4-NFE follows the same scaling trend. These gains reflect the combined pretraining recipe and indicate that Hi-AM retains strong scalability alongside its compact footprint (\cref{sec:suppl-breakdown}).

\paragraph{Few-step effectiveness.}
Halving action denoising from $K=4$ to $K=2$ lowers inference latency by 26.5\% (from 95.78\,ms in \cref{tab:main} to 70.36\,ms) without sacrificing accuracy: 2-NFE stays within 0.40 points of 4-NFE from scratch and slightly outperforms it on most pretrained metrics (LIBERO, LIBERO-Plus, C2R, and RoboTwin average), trailing modestly only on C2C. This accords with action iMF's interval-average update (\cref{sec:dual-imf}), which we isolate against standard flow matching in \cref{sec:abl-arch}.

\begin{figure*}[t]
  \centering
  \includegraphics[width=\textwidth]{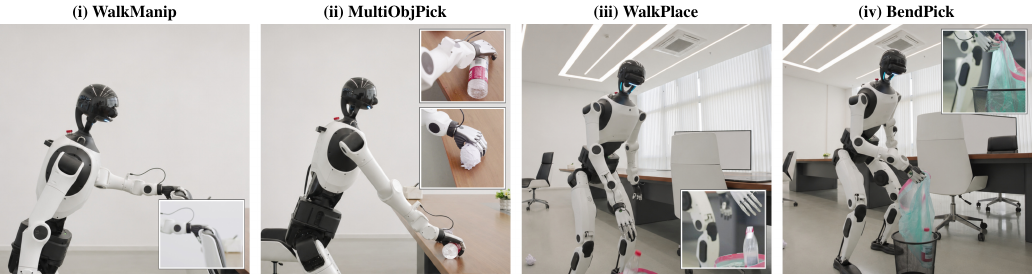}
  \caption{\textbf{Real-world tasks.} Keyframes of the four humanoid loco-manipulation tasks; insets show the manipulation in close-up.}
  \label{fig:real-tasks}
\end{figure*}

\subsection{Real-World Humanoid Loco-Manipulation}
\label{sec:real}

We deploy Hi-AM on a full-size bipedal humanoid equipped with an onboard NVIDIA Jetson~Thor across two low-level control regimes: whole-body control (\cref{sec:real-wbc}) and decoupled upper-body and base-velocity loco-manipulation (\cref{sec:real-locomanip}). All real-world policies are trained from scratch and run entirely onboard.

\subsubsection{Whole-Body Control Tasks}
\label{sec:real-wbc}

We first evaluate four whole-body control (WBC) tasks (\cref{fig:real-tasks}):
(i)~\emph{WalkManip}: walk to a conference table and move the chair away;
(ii)~\emph{MultiObjPick}: pick up a bottle and a paper ball from the table;
(iii)~\emph{WalkPlace}: walk to a trash bin and throw the bottle into it;
(iv)~\emph{BendPick}: bend down and pick up a trash bag.

For each task, we collect 200 real-robot demonstrations for training. We compare with Fast-WAM~\cite{fastwam} and $\pi_{0.5}$~\cite{intelligence2025pi05}, running 10 trials per task for each method with all inference executed onboard.
As shown in \cref{tab:real}, Hi-AM succeeds in 34 of 40 trials (85\%), compared with 17 for $\pi_{0.5}$ and 12 for Fast-WAM, achieving the highest success count on every task with at least 8 successes out of 10.

\begin{table}[t]
\centering
\footnotesize
\setlength{\tabcolsep}{3pt}
\begin{tabularx}{\columnwidth}{l*{5}{>{\centering\arraybackslash}X}}
\toprule
Method & \hd{Walk}{Manip} & \hd{MultiObj}{Pick} & \hd{Walk}{Place} & \hd{Bend}{Pick} & Total \\
\midrule
Fast-WAM~\cite{fastwam} & 5 & 1 & 3 & 3 & 12\,/\,40 \\
$\pi_{0.5}$~\cite{intelligence2025pi05} & 5 & 5 & 4 & 3 & 17\,/\,40 \\
\rowcolor{black!6}
Hi-AM (ours) & \textbf{8} & \textbf{9} & \textbf{9} & \textbf{8} & \textbf{34\,/\,40} \\
\bottomrule
\end{tabularx}
\caption{\textbf{Real-world whole-body control (WBC) tasks.} Number of successes out of 10 onboard trials per task.}
\label{tab:real}
\end{table}

\subsubsection{Decoupled Loco-Manipulation Tasks}
\label{sec:real-locomanip}

To evaluate generality across control interfaces and end-effector hardware, we further deploy Hi-AM atop a decoupled upper-body and base-velocity controller across four real-world loco-manipulation tasks (10 onboard trials per task):
(i)~\emph{PotSpongePick}: pick up a pot and a sponge from a stove;
(ii)~\emph{DualJarPick}: pick up two seasoning jars bimanually;
(iii)~\emph{OilCabinetPlace}: walk to a low cabinet, squat down, pull out the cabinet tray, and place an oil bottle onto it;
(iv)~\emph{TableDualPick}: walk up to a table and pick up a bottle and a fruit bimanually.

The first three tasks are drawn from three long-horizon kitchen workflows, each trained jointly on 100 mixed multi-subtask demonstrations covering the full workflow, whereas \emph{TableDualPick} is trained as a standalone task with 200 demonstrations. Evaluating one representative subtask per kitchen workflow alongside \emph{TableDualPick} provides a controlled measure of per-stage reliability, where from-scratch Hi-AM succeeds in 28 of 40 onboard trials (70.0\%, \cref{tab:real-locomanip}). Moreover, joint multi-subtask training not only sustains reliable per-stage execution but also enables the same policy to chain constituent subtasks continuously across the complete kitchen workflows (\cref{fig:suppl-kitchen-tasks}). Hardware configurations (dexterous hands vs.\ parallel grippers) and complete task protocols are detailed in \cref{sec:suppl-real}.

\begin{table}[t]
\centering
\footnotesize
\setlength{\tabcolsep}{4.5pt}
\begin{tabularx}{\columnwidth}{Xcc}
\toprule
Task (Decoupled Loco-Manip) & Demos & Success \\
\midrule
PotSpongePick & 100 & 5\,/\,10 \\
DualJarPick & 100 & 8\,/\,10 \\
OilCabinetPlace & 100 & 7\,/\,10 \\
TableDualPick & 200 & 8\,/\,10 \\
\midrule
\rowcolor{black!6}
\textbf{Total} & -- & \textbf{28\,/\,40 (70.0\%)} \\
\bottomrule
\end{tabularx}
\caption{\textbf{Real-world decoupled loco-manipulation tasks.} Onboard success rates (out of 10 trials per task) of from-scratch Hi-AM atop the decoupled upper-body and base-velocity controller.}
\label{tab:real-locomanip}
\end{table}

\subsection{Inference Efficiency}
\label{sec:efficiency}

A control cycle of Hi-AM executes one forward pass of the narrow video backbone followed by $K$ passes of the action branch reusing the cached visual states $\mathcal{C}_n$; the wide DDT velocity head, the iMF Jacobian--vector products, and the pretraining spatial heads and depth teacher are omitted at deployment. Under the matched eager-PyTorch RTX~5090 benchmark in \cref{tab:main}, Hi-AM runs in 70.36\,ms (14.2\,Hz) at 2-NFE, reducing latency by 26.5\% relative to 4-NFE (95.78\,ms, 10.4\,Hz). At 2-NFE, Hi-AM is $2.1\times$ faster than Fast-WAM (148.52\,ms), $6.6\times$ faster than OpenWAM-$\alpha$ (465.75\,ms), and $1.4\times$ faster than the single-step distilled 5B Flash-WAM (98.88\,ms). Although Light-WAM (36.69\,ms) and Efficient-WAM (66.17\,ms) achieve lower latency, both exhibit substantially larger OOD drops on LIBERO-Plus (37.15 and 65.62 points, compared with 26.01 points for from-scratch Hi-AM and 15.89 points with pretraining). On the onboard NVIDIA Jetson~Thor, our optimized deployment runtime supports 5\,Hz replanning and smooth closed-loop control via asynchronous Real-Time Chunking~\cite{black2025rtc,black2025trainingrtc} (per-stage latency breakdown and deployment protocol in \cref{sec:suppl-async}).

\subsection{Ablation Studies}
\label{sec:ablation}

Each ablation modifies a single factor of the from-scratch 4-NFE model while holding the training recipe fixed.

\subsubsection{World Representation}
\label{sec:abl-repr}

\begin{table}[t]
\centering
\footnotesize
\setlength{\tabcolsep}{4.5pt}
\begin{tabularx}{\columnwidth}{Xlcc}
\toprule
Prediction space & Type & LIBERO & LIBERO-Plus \\
\midrule
Video-VAE latents$^\ast$ & reconstruction & 88.55 & 32.23 \\
V-JEPA~2.1~\cite{murlabadia2026vjepa21} & semantic & \textbf{94.55} & 65.21 \\
\rowcolor{black!6}
DINOv3~\cite{simeoni2025dinov3} (default) & semantic & 94.10 & \textbf{68.52} \\
\bottomrule
\end{tabularx}
\caption{\textbf{Ablation on the world representation.} The architecture and training recipe are unchanged; only the space in which the future is predicted differs. $^\ast$The VAE variant uses four video denoising steps at inference. Success rates in \%.}
\label{tab:ablation-repr}
\end{table}

\cref{tab:ablation-repr} varies only the future prediction space while leaving the rest of Hi-AM unchanged. Predicting in reconstruction-oriented video-VAE latents yields 88.55\% on LIBERO and 32.23\% on LIBERO-Plus, even when granted four video denoising steps at inference. Switching to a frozen semantic feature space more than doubles OOD success: a compact backbone struggles to learn transferable visual semantics and temporal dynamics simultaneously from limited demonstrations, whereas a frozen semantic encoder relieves the first burden.

Moreover, this benefit is not specific to DINOv3. Replacing DINOv3 with V-JEPA~2.1, a self-supervised video encoder trained with a distinct objective, achieves 94.55\% on LIBERO and 65.21\% on LIBERO-Plus, closely matching the default configuration without modifying the narrow backbone, wide head, or world-to-action interface. Hi-AM thus serves as a general architecture for predicting dynamics in high-dimensional semantic spaces and can readily incorporate stronger visual encoders as they emerge.

\subsubsection{Architecture Components}
\label{sec:abl-arch}

\begin{table}[t]
\centering
\footnotesize
\setlength{\tabcolsep}{5pt}
\begin{tabularx}{\columnwidth}{Xcc}
\toprule
Variant & LIBERO & LIBERO-Plus \\
\midrule
\rowcolor{black!6}
Hi-AM (full) & 94.10 & \textbf{68.52} \\
\midrule
w/o wide DDT head & 93.15 & 55.29 \\
w/o visual token reweighting & \textbf{97.00} & 63.32 \\
w/o dual iMF & 93.70 & 60.23 \\
\bottomrule
\end{tabularx}
\caption{\textbf{Ablation on architecture components.} Each row removes one component from the full 4-NFE from-scratch model. Success rates in \%.}
\label{tab:ablation-arch}
\end{table}

\paragraph{Wide DDT head.}
Removing the wide DDT head so that the narrow backbone regresses high-dimensional velocities directly leads to the largest OOD degradation, lowering success by 0.95 points on LIBERO and by 13.23 points on LIBERO-Plus (\cref{tab:ablation-arch}). Since the head is discarded at deployment, this gain incurs no inference overhead: providing a wide velocity pathway alleviates the dimensional bottleneck on the narrow backbone, improving the quality of the cached hidden states passed to the action branch.

\paragraph{Dual iMF.}
Replacing dual iMF with standard flow matching in both branches (evaluated at the same $K=4$ action steps) reduces success from 94.10\% to 93.70\% on LIBERO and from 68.52\% to 60.23\% on LIBERO-Plus ($-$8.29 points). This gap under distribution shift accords with the analysis in \cref{sec:dual-imf}: under flow matching, the single video pass at pure noise targets the conditional mean of future latents while few-step action updates incur tangent discretization error, weakening future conditioning and trajectory precision. Directly isolating this effect at $K=4$ also corroborates why dual iMF preserves accuracy when reducing action evaluations further to $K=2$ in \cref{tab:pretrain}.

\paragraph{Visual token reweighting.}
Removing the token scorer improves in-distribution success (97.00\% vs.\ 94.10\%) while lowering OOD performance under perturbation (63.32\% vs.\ 68.52\%), a characteristic pattern of in-distribution overfitting. With ungated attention over all visual tokens, the action branch can rely on spurious visual cues that remain consistent in training scenes but degrade under changes in viewpoint, background, or lighting. Conditioning the soft gates on the instruction and robot state mitigates this shortcut, trading 2.90 points of in-distribution score for 5.20 points of OOD robustness. For real-world deployment, where test scenes routinely differ from training environments, this represents a more favorable operating point.
\section{Conclusion}
\label{sec:conclusion}

We presented Hi-AM, a compact 0.9B world--action model whose efficiency stems from rethinking how world dynamics are represented, modeled, and leveraged for control rather than from compressing a multi-billion-parameter video-generation model. By predicting temporal dynamics in a frozen semantic feature space with a deep, narrow backbone and a training-only wide velocity head, pairing dual improved mean flows (iMF) for single-pass future conditioning and few-step action generation, and applying action-centric visual token reweighting, Hi-AM achieves strong out-of-distribution robustness even from scratch. With 2-step action denoising (70.4\,ms), it outperforms existing compact WAMs and 6B baselines on LIBERO-Plus (68.1\%), leads compact WAMs on SIMPLE, and executes onboard a real bipedal humanoid across whole-body control and decoupled loco-manipulation tasks. Paired with multi-source embodied pretraining and training-only spatial supervision, Hi-AM scales substantially at the same 0.9B parameter budget, reaching 82.2\% on LIBERO-Plus and 62.0\% average success on RoboTwin~2.0. Future work includes extending pretraining to whole-body humanoid corpora and strengthening viewpoint invariance under extreme camera shifts.

{
    \small
    \bibliographystyle{ieeenat_fullname}
    \bibliography{main}
}

\maketitlesupplementary

\appendix
\setcounter{section}{0}
\setcounter{figure}{0}
\setcounter{table}{0}
\setcounter{equation}{0}
\renewcommand{\thesection}{\Alph{section}}
\renewcommand{\thefigure}{S\arabic{figure}}
\renewcommand{\thetable}{S\arabic{table}}
\renewcommand{\theequation}{S\arabic{equation}}
\ifcsname theHsection\endcsname\renewcommand{\theHsection}{S\Alph{section}}\fi
\ifcsname theHfigure\endcsname\renewcommand{\theHfigure}{S\arabic{figure}}\fi
\ifcsname theHtable\endcsname\renewcommand{\theHtable}{S\arabic{table}}\fi
\ifcsname theHequation\endcsname\renewcommand{\theHequation}{S\arabic{equation}}\fi

This appendix provides implementation, deployment, pretraining, and evaluation details referenced in the main paper:
\begin{itemize}
    \item \cref{sec:suppl-async}: Humanoid hardware platform, control interface, Real-Time Chunking (RTC) training--inference co-design, and per-stage latency breakdown (\cref{sec:efficiency}).
    \item \cref{sec:suppl-real}: Real-world demonstration collection, task protocols, and long-horizon kitchen rollouts (\cref{sec:real}).
    \item \cref{sec:suppl-training}: Dual iMF loss, $(t,r)$ interval sampling for few-step schedules (\cref{sec:dual-imf}), and benchmark hyperparameters (\cref{sec:setup}).
    \item \cref{sec:suppl-pretrain}: Four-source robot pretraining corpus, per-source spatial supervision, loss weights, gradient gating schedule, and post-training recipes (\cref{sec:pretrain-method}).
    \item \cref{sec:suppl-breakdown}: Per-suite and per-perturbation breakdowns on LIBERO and LIBERO-Plus (\cref{sec:pretrain-exp}).
    \item \cref{sec:suppl-arch}: Semantic latent construction (\cref{sec:representation}), shared-axis 3D RoPE, parameter breakdown, sparse cache fusion, and token scorer (\cref{sec:scoring}).
    \item \cref{sec:suppl-limitations}: Real-world failure analysis, limitations, and future directions.
\end{itemize}

\section{Hardware and RTC Deployment}
\label{sec:suppl-async}

Deploying a world--action model onboard a bipedal humanoid requires aligning the hardware control interface with training--inference co-design so that the robot receives smooth whole-body commands without waiting for neural network inference.

\subsection{Platform and Control Interface}
\label{sec:suppl-hardware}

Our real-world experiments (\cref{sec:real}) are conducted on a full-size bipedal humanoid equipped with an onboard NVIDIA Jetson~Thor computer. The robot features dual 7-DoF arms, interchangeable end-effectors (dual 6-DoF dexterous hands for the four WBC tasks and the three long-horizon kitchen workflows, or dual parallel-jaw grippers for the standalone \emph{TableDualPick} task), and a single egocentric head-mounted RGB camera operating at $30\,\text{Hz}$ (resized to $224\times384$ in $H\times W$ for policy input; no wrist cameras are used). Depending on the task suite (\cref{sec:suppl-real}), Hi-AM interfaces with one of two low-level controllers running at $f_{\text{ctrl}} = 50\,\text{Hz}$: a hierarchical whole-body tracking controller~\cite{cheng2024exbody,ze2025twist,ben2025homie} for the four whole-body control (WBC) tasks, or a decoupled upper-body and base-velocity controller for the four decoupled loco-manipulation tasks (\cref{sec:real-locomanip}).

\paragraph{Action and proprioception representation.}
In the WBC suite, both the predicted action $a_n$ and the proprioceptive state $s_n$ have dimension $d_{\text{act}} = d_{\text{state}} = 47$, comprising 29 full-body joint positions (legs, waist, and dual 7-DoF arms), a 6D root orientation representation (encoding pitch, roll, and per-step yaw delta), and 12 dexterous hand joint positions/commands (6 per hand). In the three dexterous-hand long-horizon kitchen workflows under the decoupled controller, each predicted action $a_n \in \mathbb{R}^{34}$ specifies 14 dual-arm target joint positions (7 left + 7 right), 2 head joints, 3 base locomotion velocity commands $(v_x, v_y, \omega_z)$, 1 standing height target, 2 waist pitch/yaw targets, and 12 dexterous hand commands; the measured proprioceptive state $s_n \in \mathbb{R}^{31}$ contains the corresponding arm, head, waist, height, and hand states (excluding the 3 base velocity commands) and is zero-padded to 34 dimensions before the state encoder. For the standalone parallel-gripper task (\emph{TableDualPick}), the 12 dexterous-hand dimensions are replaced by the two parallel-jaw gripper open/close commands and states under the same decoupled controller interface.

\subsection{RTC Training and Execution}
\label{sec:suppl-async-scheme}

\paragraph{RTC prefix-conditioned action training.}
To bridge inference latency without post-hoc trajectory blending, following training-time Real-Time Chunking~\cite{black2025rtc,black2025trainingrtc}, we train the real-robot action branch with random prefix conditioning on the $H=32$ action chunk (at $f_{\text{pol}}=30\,\text{Hz}$). For each training sample, we draw a prefix length $d_{\text{pre}} \sim \mathcal{U}\{0, 1, \ldots, 9\}$, spanning $0\text{--}0.3\,\text{s}$ and covering the end-to-end inference and communication latency budgets of both workstation and onboard edge deployment. The first $d_{\text{pre}}$ action steps are provided cleanly without noise and pinned to flow timestamps $t_A = r_A = 0$, while the remaining $H - d_{\text{pre}}$ suffix steps are noised and conditioned on the sampled $(t_A, r_A)$. Analogous to holding the clean observed frame $z_n$ fixed in the video branch, clean prefix action tokens carry a zero tangent inside the action JVP (\cref{sec:suppl-imf}) and are masked out of the action MSE loss so supervision applies only to the predicted suffix.

\paragraph{Asynchronous closed-loop execution.}
At deployment, Hi-AM predicts $H = 32$ policy actions at $30\,\text{Hz}$; for each chunk, we take the first $30$ policy steps ($1.0\,\text{s}$) and smoothly interpolate them to $50$ execution steps for the $50\,\text{Hz}$ low-level controllers (\cref{sec:suppl-hardware}). Policy inference and command execution run in two decoupled asynchronous workers communicating via a shared chunk buffer, with RTC scheduling aligned on the $30\,\text{Hz}$ policy grid:
\begin{enumerate}
    \item \textbf{Warm-start alignment:} The closed-loop execution clock starts only after the first predicted chunk arrives, avoiding cold-start latency on the initial cycle.
    \item \textbf{Asynchronous RTC inference loop:} While our optimized onboard 4-NFE runtime ($137.21\,\text{ms}$, \cref{tab:suppl-latency}) supports replanning above $5\,\text{Hz}$ (\cref{sec:efficiency}), in closed-loop execution we trigger a new planning cycle every $s_{\text{replan}} = 15$ policy steps ($0.5\,\text{s}$, $2\,\text{Hz}$) to match the execution horizon and maintain a steady trajectory cadence. At each trigger, the inference worker snapshots the latest synchronized observation $o_n$ and proprioception $s_n$, reads the next $d_{\text{pre}} = 6$ already-committed policy steps ($0.2\,\text{s}$) from the active chunk as the clean RTC prefix $A_{\text{pre}}$, and executes Algorithm~S1 (\cref{fig:suppl-algo}) with $A_{\text{pre}}$ clamped at $t_A = r_A = 0$ across all $K$ action steps. This fixed $6$-step prefix lies within the training range ($d_{\text{pre}} \in \{0,\ldots,9\}$) and absorbs onboard inference and I/O latency before the handoff point, leaving $9$ buffered tail steps ($0.3\,\text{s}$) as safety margin.
    \item \textbf{Direct hard chunk switching:} While inference runs in the background, the execution worker streams interpolated $50\,\text{Hz}$ commands to the active low-level controller. At the handoff tick following the committed $6$-step prefix, the controller switches directly to the new chunk's suffix without post-hoc temporal ensembling or cross-chunk averaging; boundary continuity is enforced by RTC prefix inpainting.
\end{enumerate}

\begin{figure}[tb]
\centering
\footnotesize
\renewcommand{\arraystretch}{1.03}
\begin{tabular}{@{}>{\raggedleft\arraybackslash}p{1.6em}@{\hspace{0.6em}}>{\raggedright\arraybackslash}p{\dimexpr\columnwidth-2.2em\relax}@{}}
\toprule
\multicolumn{2}{@{}p{\columnwidth}@{}}{\textbf{Algorithm S1:} Onboard Control Cycle of Hi-AM with RTC} \\
\midrule
\multicolumn{2}{@{}p{\columnwidth}@{}}{\raggedright
\textbf{Input:} Visual observation $o_n$, proprioception $s_n$, instruction $\ell$, shifted schedule $(t_0,\ldots,t_K)$ with $K{=}4$ ($(1, \tfrac{15}{16}, \tfrac{5}{6}, \tfrac{5}{8}, 0)$) or $K{=}2$ ($(1, \tfrac{2}{3}, 0)$) (\cref{sec:suppl-imf}), optional committed RTC prefix $A_{\text{pre}} \in \mathbb{R}^{d_{\text{pre}} \times d_{\text{act}}}$.} \\
\multicolumn{2}{@{}p{\columnwidth}@{}}{\raggedright
\textbf{Output:} Predicted action chunk $A_n \in \mathbb{R}^{H \times d_{\text{act}}}$.} \\
\midrule
1:  & Encode observed image(s) with frozen $\mathcal{E}$ (\cref{eq:suppl-rae}): $z_n \leftarrow \mathcal{E}(o_n)$. \\
2:  & Embed proprioception $s_n$ (instruction $\ell$ cached offline per episode). \\
3:  & Sample initial future noise $\epsilon_V \sim \mathcal{N}(0, I)$ for $F = 4$ future frames. \\
4:  & \textbf{Single video pass} (block 20, DDT head, and pretraining spatial heads omitted, \cref{tab:suppl-arch}): run narrow Video DiT at $(t_V, r_V) = (1, 0)$ on $[z_n, \epsilon_V]$ and cache fused K/V pairs $\mathcal{C}_n$ at seven sparse depths $g \in \mathcal{G}$ (\cref{eq:suppl-cache}, \cref{sec:suppl-backbone}). \\
5:  & Sample action noise $A^{(0)} \sim \mathcal{N}(0, I)$; if RTC is enabled, clamp $A^{(0)}_{1:d_{\text{pre}}} \leftarrow A_{\text{pre}}$ at $t_A = r_A = 0$. \\
6:  & \textbf{for} $k = 0, \ldots, K-1$ \textbf{do} \\
7:  & \setlength{\leftskip}{1.2em}Compute per-site soft visual gates $m_j(t_k)$ (\cref{eq:score,eq:gating}) with anchors fixed at $m_j = 1$. \\
8:  & \setlength{\leftskip}{1.2em}Predict $u^{(k)} \leftarrow u_\theta^A(A^{(k)}, t_k, t_{k+1};\,\mathcal{C}_n, \{m_j\})$ with cached $\mathcal{C}_n$. \\
9:  & \setlength{\leftskip}{1.2em}Update suffix $A^{(k+1)} \leftarrow A^{(k)} - (t_k - t_{k+1})\,u^{(k)}$ (\cref{eq:action-update}) (RTC prefix clamped). \\
10: & \textbf{end for} \\
11: & \textbf{return} $A_n \leftarrow A^{(K)}$ (un-normalized to robot action space). \\
\bottomrule
\end{tabular}
\caption{\textbf{Deployment inference procedure of Hi-AM.} Each cycle runs one pass of the pruned video backbone and $K \in \{2, 4\}$ passes of the action branch over cached visual states $\mathcal{C}_n$ with optional RTC prefix clamping.}
\label{fig:suppl-algo}
\end{figure}

\subsection{Runtime and Latency Breakdown}
\label{sec:suppl-latency}

Whereas \cref{tab:main} and \cref{sec:efficiency} benchmark eager-PyTorch RTX~5090 latency under a common cross-method protocol ($95.78\,\text{ms}$ at 4-NFE and $70.36\,\text{ms}$ at 2-NFE on two $224\times224$ views including $256\to224$ resizing and 128-token padded text, with BF16 DINOv3-L and no CUDA Graph or \texttt{torch.compile}), real-world onboard deployment applies standard, output-preserving runtime optimizations: omitting the training-only DDT velocity head and final video block (\cref{tab:suppl-arch}), reusing the single-pass Video DiT cache $\mathcal{C}_n$ across all $K$ action denoising steps, precomputing static constants, and executing the forward pass via CUDA Graph replay to reduce repeated computation and host scheduling overhead.

\cref{tab:suppl-latency} reports the per-stage latency of generating a 32-step action chunk on an NVIDIA RTX~5090 and on the onboard NVIDIA Jetson~Thor, measured on the same recorded humanoid inputs at batch size 1 and averaged over 10 runs. At $K=4$, the optimized deployment runtime achieves $40.37\,\text{ms}$ on RTX~5090 and $137.21\,\text{ms}$ on Jetson~Thor, fitting well within the $200\,\text{ms}$ ($5\,\text{Hz}$) onboard replanning budget while leaving headroom for sensor I/O and control communication. Reducing action denoising to $K=2$ halves the Action DiT and token-scorer latency on both platforms ($18.23\to9.01\,\text{ms}$ on RTX~5090; $46.21\to23.06\,\text{ms}$ on Jetson~Thor), lowering total latency to $30.50\,\text{ms}$ on RTX~5090 and $114.70\,\text{ms}$ on Jetson~Thor. On Jetson~Thor, the single-pass Video DiT backbone remains the primary runtime cost ($77.30\,\text{ms}$, accounting for $56.3\%$ of total time at $K=4$ and $67.4\%$ at $K=2$).

\begin{table}[htb]
\centering
\footnotesize
\setlength{\tabcolsep}{3.5pt}
\renewcommand{\arraystretch}{0.96}
\begin{tabularx}{\columnwidth}{Xcc}
\toprule
Inference stage & RTX~5090 (ms) & Jetson~Thor (ms) \\
\midrule
Visual encoder $\mathcal{E}$ (DINOv3-L) & 4.00 & 11.94 \\
Video DiT ($1\times$ pass, cache $\mathcal{C}_n$) & 17.54 & 77.30 \\
Pre-/post-processing \& overhead & 0.60 & 1.76 \\
\midrule
Action DiT + scorer ($K{=}4$ steps) & 18.23 & 46.21 \\
\rowcolor{black!6}
\textbf{Total latency ($K{=}4$, 4-NFE)} & \textbf{40.37} & \textbf{137.21} \\
\midrule
Action DiT + scorer ($K{=}2$ steps) & 9.01 & 23.06 \\
\rowcolor{black!6}
\textbf{Total latency ($K{=}2$, 2-NFE)} & \textbf{30.50} & \textbf{114.70} \\
\bottomrule
\end{tabularx}
\caption{\textbf{Per-stage inference latency.} Each entry is the mean of 10 warm batch-one CUDA Graph replays generating 32-step action chunks from the same recorded $224\times384$ ($H\times W$) RGB frames and fixed robot state. The runtime omits unused video prediction, precomputes static constants, and caches language embeddings. CUDA events measure GPU stages. Wall-clock totals include pre- and post-processing but exclude camera acquisition, native resizing, communication, and actuation.}
\label{tab:suppl-latency}
\end{table}

\section{Real-World Task Protocols}
\label{sec:suppl-real}

To evaluate Hi-AM's generality across heterogeneous control interfaces, we deploy the same policy architecture atop two distinct downstream controllers (\cref{sec:suppl-hardware}): \emph{WBC} (tracking full-body joint angles) and \emph{Loco-Manip} (combining upper-body joint targets with lower-body velocity and height commands). Hi-AM executes reliably under both regimes without architectural changes, while the distinct walking gaits across the two suites reflect the underlying low-level controllers.

\paragraph{Demonstration collection.}
All real-world demonstrations are collected via teleoperation at $30\,\text{Hz}$, covering natural variations in starting posture and object placement. We collect 200 demonstrations per task for the four WBC tasks (\cref{sec:real-wbc}), 100 multi-subtask demonstrations per workflow for the three long-horizon dexterous-hand kitchen workflows (\emph{KitchenTidy}, \emph{SeasoningRack}, and \emph{OilCabinet}), and 200 demonstrations for the standalone parallel-gripper task (\emph{TableDualPick}) in \cref{sec:real-locomanip}.

\paragraph{Whole-body control (WBC) suite (4 tasks).}
All methods in \cref{tab:real} (Hi-AM, Fast-WAM~\cite{fastwam}, and $\pi_{0.5}$~\cite{intelligence2025pi05}) are trained on the same 200 demonstrations per task and evaluated onboard for 10 trials per task under matched initial configurations. A trial is scored as a success only if the full sequence completes cleanly without instability or human intervention:
\begin{enumerate}
    \item \textbf{WalkManip} (\cref{fig:real-tasks}i): Starting parallel to the edge of a conference table, the humanoid walks behind an office chair, turns $90^\circ$ toward the chair, places its left hand on the backrest, and moves the chair clear of the table. \emph{Success criterion:} The robot accurately walks behind the chair and moves it away, completing the entire trajectory smoothly with no pause or stall exceeding $2\,\text{s}$.
    \item \textbf{MultiObjPick} (\cref{fig:real-tasks}ii): Standing before the conference table with a water bottle and a crumpled paper ball, the humanoid picks up both objects via coordinated bimanual manipulation. \emph{Success criterion:} Both the water bottle and the crumpled paper ball are cleanly grasped and lifted off the table, with neither object slipping from the hands throughout execution.
    \item \textbf{WalkPlace} (\cref{fig:real-tasks}iii): Holding a water bottle, the humanoid walks to a floor trash bin, aligns its upper body, and releases the bottle into the bin. \emph{Success criterion:} The robot reaches the trash bin with a stable gait (no stumbling or loss of balance) and drops the bottle cleanly inside the bin.
    \item \textbf{BendPick} (\cref{fig:real-tasks}iv): Facing a trash bag resting low in front of it, the humanoid bends its waist and squats down using whole-body balance control, reaches out to lift the trash bag, and returns to an upright stance. \emph{Success criterion:} The robot bends and squats smoothly, lifts the trash bag cleanly, and stands back upright while maintaining continuous bipedal balance without stumbling.
\end{enumerate}

\paragraph{Decoupled loco-manipulation suite (4 tasks).}
In \cref{sec:real-locomanip} (\cref{tab:real-locomanip}), we quantitatively evaluate four tasks under the decoupled upper-body and base-velocity controller (10 onboard trials each, from scratch). The first three tasks use dual 6-DoF dexterous hands and correspond to representative subtasks extracted from three multi-subtask long-horizon kitchen workflows (100 mixed multi-subtask demonstrations per workflow), whereas the fourth task uses dual parallel-jaw grippers and is trained as a standalone task (200 demonstrations):
\begin{enumerate}
    \item \textbf{KitchenTidy} (evaluated subtask: \emph{PotSpongePick}, 5/10): Standing in front of a stove, the humanoid lifts a pot with its left hand, picks up a sponge with its right hand and moves it across the stove from one side to the other, then turns around, walks to the sink while holding the pot, and places the pot inside the sink. \emph{Evaluated subtask criterion:} Both the pot and the sponge are cleanly grasped and lifted from the stove. \emph{Full long-horizon rollout:} The sponge is transferred across the stove and the pot is carried stably and placed into the sink.
    \item \textbf{SeasoningRack} (evaluated subtask: \emph{DualJarPick}, 8/10): The humanoid picks up two seasoning jars from the countertop using both hands, steps back and walks to a two-tier rack, and places one jar on the upper shelf and the other on the lower shelf. \emph{Evaluated subtask criterion:} Both seasoning jars are cleanly grasped and lifted off the countertop bimanually. \emph{Full long-horizon rollout:} Both jars are transported without dropping and placed upright on the upper and lower shelves.
    \item \textbf{OilCabinet} (evaluated subtask: \emph{OilCabinetPlace}, 7/10): The humanoid picks up an oil bottle with its right hand, walks to a low cabinet and squats down, pulls out the cabinet tray with its left hand, places the oil bottle upright on the extended tray, pushes the cabinet tray back in, and stands back up. \emph{Evaluated subtask criterion:} The robot approaches the cabinet, squats down, pulls out the cabinet tray, and places the oil bottle onto the tray. \emph{Full long-horizon rollout:} After placing the oil bottle upright on the extended tray, the robot pushes the tray back into the cabinet and returns to an upright stance while maintaining balance.
    \item \textbf{TableDualPick} (standalone parallel-gripper task, 8/10): Equipped with dual parallel-jaw grippers, the humanoid walks up to a table and bimanually grasps and lifts a bottle and a fruit. \emph{Success criterion:} The robot approaches the table stably and cleanly grasps and lifts both the bottle and the fruit off the table without dropping either object.
\end{enumerate}

\begin{figure*}[t]
    \centering
    \includegraphics[width=\textwidth]{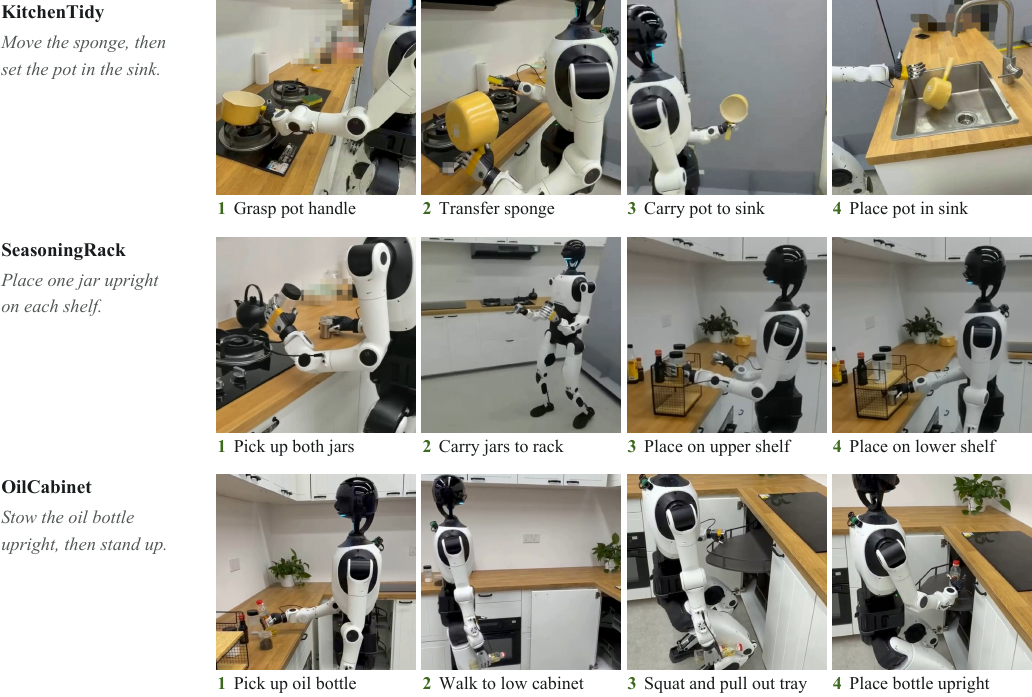}
    \caption{\textbf{Long-horizon real-world kitchen workflows.}
    Rows show \mbox{\emph{KitchenTidy}}, \mbox{\emph{SeasoningRack}}, and
    \mbox{\emph{OilCabinet}} from top to bottom. Each row shows four stages of
    an onboard Hi-AM rollout from left to right. In \mbox{\emph{OilCabinet}},
    the robot pushes the cabinet tray back in and stands up after the last frame.}
    \label{fig:suppl-kitchen-tasks}
\end{figure*}

\Cref{fig:suppl-kitchen-tasks} illustrates the full long-horizon progression for the three dexterous-hand kitchen workflows. Unedited $1\times$ real-time onboard rollout videos for all eight real-world tasks are available on the project webpage.

\section{Dual iMF and Training Details}
\label{sec:suppl-training}

\subsection{Joint Loss and \texorpdfstring{$(t,r)$}{(t,r)} Sampling}
\label{sec:suppl-imf}

Building on the improved MeanFlow (iMF) objective~\cite{geng2025imf} (\cref{sec:dual-imf}), each branch ($x \in \{Z_n, A_n\}$) regresses the compound velocity $\widehat{v}_\theta = u_\theta(x_t, t, r) + (t - r)\operatorname{sg}\!\bigl[\mathrm{D}_t u_\theta(x_t, t, r)\bigr]$ onto $\epsilon - x$ with per-coordinate MSE $e = D^{-1}\lVert \widehat{v}_\theta - (\epsilon - x) \rVert_2^2$, where $\mathrm{D}_t u_\theta = \partial_t u_\theta + (\partial_{x_t} u_\theta)\,u_\theta(x_t, t, t)$ is evaluated in FP32 via one forward-mode JVP (shared-boundary variant, $w_u = 1, w_v = 0$). Our WAM training introduces three branch-coupling adaptations:
\begin{itemize}
    \item \textbf{JVP isolation:} The clean observed frame $z_n$ carries a zero tangent in the video JVP. Inside the action JVP, the visual cache $\mathcal{C}_n$ is held constant for efficiency, while the outer loss $\mathcal{L}_A$ still back-propagates through $\mathcal{C}_n$ into the video backbone and token scorers.
    \item \textbf{Adaptive joint loss:} We train with $\mathcal{L} = \mathcal{L}_A + \mathcal{L}_V$, combining unweighted action MSE with an adaptively re-weighted video loss:
    \begin{equation}
    \mathcal{L}_A = \mathbb{E}\bigl[e_A\bigr], \qquad
    \mathcal{L}_V = \kappa\,\mathbb{E}\!\left[\frac{e_V}{\operatorname{sg}(e_V + \delta)}\right],
    \label{eq:suppl-loss}
    \end{equation}
    where $\delta = \delta_{\text{sum}} / D_V$ ($\delta_{\text{sum}} = 0.01$) and $\kappa$ is calibrated once from baseline flow-matching residuals ($\kappa = 2.318$ on humanoid tasks in real-world deployment and SIMPLE; $2.341$ on from-scratch LIBERO).
    \item \textbf{Zero-anchored interval conditioning:} Interval span $h = t - r$ enters each branch via a zero-anchored residual MLP $\Delta e(h) = \psi(h) - \psi(0)$ (width 128, SiLU) added to the time embedding, maintaining zero interval perturbation on the flow-matching diagonal $r = t$ during diagonal warm-up ($N_{\text{warm}}$ steps in \cref{tab:suppl-hparams}) and when loading flow-matching pretrained weights (\cref{sec:suppl-pretrain}).
\end{itemize}

\paragraph{Time-interval $(t, r)$ sampling for few-step schedules.}
For both branches, upper flow time $t$ is drawn from a shifted logit-normal map $\phi_s(u) = \frac{s\,u}{1+(s-1)u}$ with $u \sim \operatorname{LogitNormal}(0,1)$ ($s_V = 8$, $s_A = 5$), and independently clamped to $t = 1$ with probability $0.25$:
\begin{itemize}
    \item \textbf{Video branch (single-pass supervision):} At deployment, the video backbone runs once at pure noise to build
    \begin{equation}
    \mathcal{C}_n = \operatorname{Cache}_{\theta_V}\!\bigl(z_n, \epsilon,\, t_V{=}1,\, r_V{=}0;\, \ell, s_n\bigr).
    \label{eq:suppl-cache}
    \end{equation}
    After diagonal warm-up, $r_V$ is sampled as $r_V = t_V$ ($50\%$), $r_V = 0$ ($25\%$), or $r_V \sim \mathcal{U}(0, t_V)$ ($25\%$). Combined with the $25\%$ endpoint mass at $t_V = 1$, the exact deployment pass $(t_V, r_V) = (1, 0)$ is directly supervised on $6.25\%$ of training samples.
    \item \textbf{Action branch ($K=2$ and $K=4$ schedules):} Target time $r_A$ is sampled as $r_A = t_A$ ($50\%$), $r_A = 0$ ($20\%$), or intermediate intervals ($30\%$: continuous $r_A \sim \mathcal{U}(0, t_A)$ on real-world humanoid tasks, paired with RTC prefix conditioning in \cref{sec:suppl-async-scheme}; split into $10\%$ continuous and $20\%$ discrete deployment-grid intervals covering both $(K{=}2, s_A{=}2)$ and $(K{=}4, s_A{=}5)$ on manipulation benchmarks). At inference, the action branch integrates FP32 steps (\cref{eq:action-update}) along $t_k = \phi_{s_A}(1 - k/K)$, yielding $(1, \tfrac{15}{16}, \tfrac{5}{6}, \tfrac{5}{8}, 0)$ for 4-NFE ($s_A{=}5$) and $(1, \tfrac{2}{3}, 0)$ for 2-NFE ($s_A{=}2$), recomputing the lightweight token gates $m_j(t_k)$ at each step over the shared cache $\mathcal{C}_n$.
\end{itemize}

\subsection{Training Hyperparameters}
\label{sec:suppl-hparams}

From-scratch models are trained on $8\times$ NVIDIA H100 GPUs using AdamW ($\beta_1{=}0.9, \beta_2{=}0.95$, weight decay $0.01$, gradient clip $1.0$), a cosine schedule ($1.5{\times}10^{-4}\!\to\!1{\times}10^{-6}$), BF16 backbone precision with FP32 JVP and action SDPA, proprioception dropout $0.2$, and no EMA (with shared $s_V{=}8.0$, $s_A{=}5.0$, $\delta_{\text{sum}}{=}0.01$, and $\beta{=}0.75$). \cref{tab:suppl-hparams} lists benchmark-specific hyperparameters for from-scratch evaluations; pretraining and post-training recipes are detailed in \cref{sec:suppl-pretrain}.

\begin{table*}[tb]
\centering
\footnotesize
\setlength{\tabcolsep}{4pt}
\renewcommand{\arraystretch}{0.96}
\begin{tabularx}{\textwidth}{l*{5}{>{\centering\arraybackslash}X}}
\toprule
Hyperparameter & Real (WBC) & Real (Loco-Manip) & SIMPLE & LIBERO & RoboTwin~2.0 \\
\midrule
Camera views \& res.\ ($H{\times}W$) & $1{\times}224{\times}384$ & $1{\times}224{\times}384$ & $1{\times}288{\times}512$ & $2{\times}224{\times}224$ & $3{\times}224{\times}224^{\ddagger}$ \\
Patch grid ($H_p{\times}W_p$, $P$) & $14{\times}24$ ($336$) & $14{\times}24$ ($336$) & $18{\times}32$ ($576$) & $14{\times}28$ ($392$) & $14{\times}42$ ($588$) \\
Action horizon $H$ / dim $d_{\text{act}}$ & $32$ / $47$ & $32$ / $34$ & $48$ / $36$ & $32$ / $7$ & $32$ / $80^{\ddagger}$ \\
Proprioception dim $d_{\text{state}}$ & $47$ & $31^{\dagger}$ & $32$ & $8$ & $80^{\ddagger}$ \\
Future offsets ($F{=}4$) & $(8,16,24,32)$ & $(8,16,24,32)$ & $(12,24,36,48)$ & $(8,16,24,32)$ & $(8,16,24,32)$ \\
Spatial anchors ($4{\times}4$/view) & $16 / 336$ & $16 / 336$ & $16 / 576$ & $16 / 196$ & $16 / 196$ \\
\midrule
Global batch size & $256$ & $256$ & $240$ & $256$ & $256$ \\
Warmup / total steps & $1{,}000$ / $20{,}000$ & $1{,}500$ / $30{,}000$ & $300$ / $10{,}000$ & $500$ / $21{,}575$ & $500$ / $21{,}260$ \\
Diagonal warm-up ($r{=}t$) & $10{,}000$ & $7{,}500$ & $0$ & $8{,}630$ & $8{,}504$ \\
Action / state normalization & z-score & $p_1/p_{99}$ bounds & min--max $[-1,1]$ & z-score & min--max $[-1,1]^{\ddagger}$ \\
RTC prefix length $d_{\text{pre}}$ & $\mathcal{U}\{0,\ldots,9\}$ & $\mathcal{U}\{0,\ldots,9\}$ & None & None & None \\
\bottomrule
\end{tabularx}
\caption{\textbf{Benchmark-specific from-scratch training hyperparameters.} Shared optimizer, precision, and flow settings are listed in \cref{sec:suppl-hparams}. For SIMPLE, the global batch size ($240$) and action horizon ($H{=}48$) follow the benchmark's own control cadence and training setup. $^{\dagger}$Dimensions shown for the dexterous-hand kitchen workflows (31 measured state coordinates zero-padded to 34); the standalone parallel-gripper task (\emph{TableDualPick}) replaces the 12 dexterous-hand dimensions with two parallel-jaw gripper commands and states. $^{\ddagger}$RoboTwin~2.0 uses three $224\times 224$ views (head + dual wrists) mapped into the unified 80-D embodiment schema, applying min--max $[-1,1]$ normalization to position and gripper dimensions while keeping 6D rotation coordinates unnormalized.}
\label{tab:suppl-hparams}
\end{table*}

\section{Embodied Pretraining Details}
\label{sec:suppl-pretrain}

\subsection{Corpus and Spatial Labels}
\label{sec:suppl-pretrain-data}

Following the multi-embodiment pretraining workflow and unified action-space design of OpenWAM~\cite{wang2026openwam}, our robot-only embodied pretraining corpus (without egocentric human video) pools four open manipulation datasets totaling $6{,}944.3$ indexed trajectory-view hours ($1{,}133$ task subsets; $67.4\text{M}$ sampleable training windows; \cref{tab:suppl-pretrain-data}), computed over all unsubsampled on-disk records at each source's native FPS (including dual-external-camera exports in OXE-DROID). Samples are drawn by first selecting a data source according to fixed mixture weights (OXE-DROID 30\%, AgiBotWorld-Beta 28\%, RoboCOIN 22\%, and InternData-A1 20\%) and then sampling a temporal window uniformly within that source. Across all sources, up to three $224\times 224$ camera views (one external/head view and up to two wrist views, with random view selection and view dropout) are concatenated into a 5-frame sequence (current frame plus $F=4$ future frames at offsets $(8,16,24,32)$), and actions/states are embedded into a unified 80-dimensional slot schema~\cite{wang2026openwam} with per-dimension validity masks.

\begin{table*}[tb]
\centering
\footnotesize
\setlength{\tabcolsep}{5pt}
\renewcommand{\arraystretch}{1.0}
\begin{tabularx}{\textwidth}{lccc>{\raggedright\arraybackslash}X}
\toprule
Data Source & Indexed Hours & Native FPS & Mix Weight & Native Spatial Supervision Contributed \\
\midrule
OXE-DROID~\cite{khazatsky2024droid} & $1{,}280.6$ & $10\,\text{Hz}$ & $30\%$ & DA3 depth (2$\times$ region-weighted ranking), 2D gripper/object/placement grounding, gripper--object 2D vector, TCP motion, future contact displacement \& timing \\
AgiBotWorld-Beta~\cite{agibot2025colosseo} & $2{,}281.0$ & $15\,\text{Hz}$ & $28\%$ & DA3 depth, rigid-EE future relative motion, current \& future bimanual inter-arm geometry \\
RoboCOIN~\cite{wu2025robocoin} & $872.5$ & $30\,\text{Hz}$ & $22\%$ & DA3 depth, rigid-EE future relative motion, broad multi-embodiment \& multi-view diversity \\
InternData-A1~\cite{tian2025interndataa1} & $2{,}510.2$ & $30\,\text{Hz}$ & $20\%$ & DA3 depth, calibrated camera-frame TCP 3D, wrist-view future TCP projection, TCP motion, current \& future bimanual geometry \\
\midrule
\rowcolor{black!6}
\textbf{Total} & \textbf{6,944.3} & -- & \textbf{100\%} & Shared Video FM + Action FM + 6 masked spatial task families (10 terms) \\
\bottomrule
\end{tabularx}
\caption{\textbf{Four-source robot embodied pretraining corpus.} On-disk indexed duration at each source's native FPS (no egocentric human video and no secondary subsampling; OXE-DROID counts dual-external-camera exports separately) and training mixture weights used during our 100k-step pretraining run, together with the native geometric supervision contributed by each source.}
\label{tab:suppl-pretrain-data}
\end{table*}

Each data source contributes complementary geometric signals without requiring uniform annotations across datasets (\cref{tab:suppl-spatial-matrix}). Every batch item initializes a common dictionary of spatial targets paired with fine-grained boolean validity masks (per sample, view, arm, and horizon); unavailable or uncalibrated attributes are masked out in \cref{eq:pretrain-loss} rather than zero-regressed, preventing conflicting targets:
\begin{itemize}
    \item \textbf{Monocular relative depth across all four sources (Group~A):} A frozen Depth Anything~3 Base (DA3-Base)~\cite{lin2025depthanything3} model runs independently on clean (pre-augmentation) valid current-frame views (respecting view dropout) to produce $14\times 14$ pooled relative depth maps and per-patch confidence maps. The depth head predicts per-view relative depth trained with $\mathcal{L}_{\text{depth}} = \mathcal{L}_{\text{dense}} + 0.25\,\mathcal{L}_{\text{edge}} + 0.10\,\mathcal{L}_{\text{rank}}$, combining confidence-weighted Smooth-L1 dense regression, spatial gradient (edge) matching, and pairwise ordinal ranking. On DROID samples with valid manipulation boxes, ranking pairs intersecting gripper, target-object, or placement regions receive $2\times$ weight.
    \item \textbf{Language-conditioned 2D grounding from DROID (Group~A):} On the $14\times 14$ primary-view feature map, auxiliary heads predict spatial heatmaps for the gripper, manipulated object, and placement region (\texttt{obj\_hm}), alongside the normalized 2D gripper-to-object displacement vector (\texttt{obj\_rel2d}).
    \item \textbf{Camera-frame 3D TCP and wrist-view future projection from InternData-A1 (Group~A):} On calibrated subsets of InternData-A1, a head-view TCP branch predicts image coordinates and log-depth $(\hat{u}, \hat{v}, \log\hat{Z})$ and recovers camera-frame 3D position via training-time intrinsics, $\hat{X} = (\hat{u}-c_x)\hat{Z}/f_x$ and $\hat{Y} = (\hat{v}-c_y)\hat{Z}/f_y$ (\texttt{tcp\_head}). For wrist views, where the current TCP projects to a nearly constant pixel location, the wrist head instead projects future TCP positions $p_{R, t+h}$ into the \emph{current} wrist camera frame $T_{R \leftarrow W_t}$ (\texttt{tcp\_wrist}), supervising where the end-effector will move within the current close-up view.
    \item \textbf{Physical-time-conditioned future relative motion across all four sources (Group~B):} Because sources operate at different control frequencies ($10$, $15$, and $30\,\text{Hz}$), future offsets $h \in \{8,16,24,32\}$ are converted to physical elapsed times $\tau_h = h / \mathrm{FPS}$ and embedded into the motion MLP. Separate heads predict frame-local relative translation $\Delta p_h = R_t^\top(p_{t+h}-p_t)$ and 6D rotation $\Delta R_h$ for measured tool center points (\texttt{mot\_tcp}, DROID and InternData-A1) and rigid end-effector mounts (\texttt{mot\_ee}, AgiBotWorld-Beta and RoboCOIN), avoiding physical offset conflation between flange and tool tip.
    \item \textbf{Future contact geometry from DROID (Group~B):} On high-confidence grasp/contact windows in DROID, a contact head predicts the 3D relative displacement to the upcoming contact event and normalized time-to-contact (\texttt{contact}).
    \item \textbf{Bimanual inter-arm geometry from AgiBotWorld-Beta and InternData-A1 (Group~B):} On valid bimanual windows, the bimanual head predicts the current inter-arm vector $d_{LR} = R_L^\top(p_R - p_L)$ (\texttt{bi\_cur}) and future inter-arm distance changes (\texttt{bi\_fut}). Crucially, \texttt{bi\_cur} is supervised \emph{only} on samples where proprioception is dropped out ($\neg\text{state\_active}$), preventing the model from bypassing visual features via direct state arithmetic.
\end{itemize}

\begin{table*}[tb]
\centering
\footnotesize
\setlength{\tabcolsep}{4pt}
\renewcommand{\arraystretch}{0.98}
\begin{tabularx}{\textwidth}{cl*{6}{>{\centering\arraybackslash}X}}
\toprule
Group & Spatial Term & DROID & AgiBot & RoboCOIN & InternData & $\lambda_j$ & $N_{\min,j}$ \\
\midrule
A & Relative depth (\texttt{depth}) & \checkmark & \checkmark & \checkmark & \checkmark & 0.015 & 16 \\
A & Object / gripper / place (\texttt{obj\_hm}) & \checkmark & -- & -- & -- & 0.008 & 16 \\
A & Gripper--object 2D (\texttt{obj\_rel2d}) & \checkmark & -- & -- & -- & 0.004 & 12 \\
A & Head-view TCP 3D (\texttt{tcp\_head}) & -- & -- & -- & \checkmark$^\ast$ & 0.008 & 8 \\
A & Wrist future TCP (\texttt{tcp\_wrist}) & -- & -- & -- & \checkmark$^\ast$ & 0.004 & 8 \\
\midrule
B & Future TCP motion (\texttt{mot\_tcp}) & \checkmark & -- & -- & \checkmark & 0.020 & 16 \\
B & Future EE motion (\texttt{mot\_ee}) & -- & \checkmark$^\ast$ & \checkmark & -- & 0.020 & 16 \\
B & Future contact (\texttt{contact}) & \checkmark$^\ast$ & -- & -- & -- & 0.010 & 8 \\
B & Current bimanual (\texttt{bi\_cur}) & -- & \checkmark$^\ast$ & -- & \checkmark$^\ast$ & 0.010 & 8 \\
B & Future bimanual (\texttt{bi\_fut}) & -- & \checkmark$^\ast$ & -- & \checkmark$^\ast$ & 0.0075 & 12 \\
\bottomrule
\end{tabularx}
\caption{\textbf{Spatial auxiliary supervision matrix, weights, and global DDP normalization floors.} Checkmarks indicate sources eligible to contribute valid labels ($^\ast$subject to calibration, contact-confidence, or proprioception-dropout filtering). $\lambda_j$: loss scalar weight and $N_{\min,j}$: minimum global effective denominator in \cref{eq:pretrain-loss}.}
\label{tab:suppl-spatial-matrix}
\end{table*}

\subsection{Pretraining and Post-Training}
\label{sec:suppl-pretrain-recipe}

\paragraph{Pretraining optimization and gradient gating.}
Pretraining runs for $100{,}000$ steps on $64$ GPUs with a global batch size of $1{,}024$ ($16$ per GPU) under a Warmup--Stable--Decay (WSD) learning-rate schedule (decay beginning at step $60{,}000$). In our current instantiation, the joint world--action term in \cref{eq:pretrain-loss} uses standard Video and Action flow matching, $\mathcal{L}_{\text{WA}} = \mathcal{L}_A^{\text{FM}} + 0.5\,\mathcal{L}_V^{\text{FM}}$, prior to downstream dual iMF post-training (extending dual iMF directly into pretraining is left for future exploration). All spatial auxiliary heads read current-frame fused values $h_{\text{geo}}$ from cache site 6 (video block 16, shape $[B, 588, 1152]$), project them to 256-D representations (preserving per-view $14\times 14$ grids for Group~A and applying masked attention pooling for Group~B), and are updated by an independent AdamW optimizer. Gradients from the two groups ($g \in \{\mathrm{A}, \mathrm{B}\}$) enter the shared video backbone through a scheduled straight-through gate:
\begin{equation}
\tilde{h}_g = \operatorname{sg}(h_{\text{geo}}) + \alpha_g(s)\bigl(h_{\text{geo}} - \operatorname{sg}(h_{\text{geo}})\bigr),
\label{eq:suppl-grad-gate}
\end{equation}
where $\operatorname{sg}(\cdot)$ denotes stop-gradient and $\alpha_{\mathrm{A}}(s), \alpha_{\mathrm{B}}(s)$ follow a staged schedule: head-only warm-up at $0$ for steps $0\text{--}2\text{k}$; Group~A ramp during $2\text{k}\text{--}6\text{k}$; Group~B ramp during $6\text{k}\text{--}12\text{k}$; active spatial supervision during $12\text{k}\text{--}60\text{k}$; linear decay to $0$ across $60\text{k}\text{--}95\text{k}$; and pure Video+Action flow matching during steps $95\text{k}\text{--}100\text{k}$ with all spatial backbone gradients disabled. When exporting the 100k checkpoint, only the core Hi-AM weights are saved; DA3-Base and all spatial heads are omitted.

\paragraph{Downstream dual iMF post-training.}
For LIBERO (\cref{tab:pretrain}), all shared backbone and cross-expert weights are loaded from the 100k pretrained checkpoint while the embodiment-specific 7-D action and 8-D state projections are newly initialized (peak LR $1\times 10^{-4}$ for backbone, $3\times 10^{-4}$ for I/O; $25{,}890$ steps: $10{,}356$ pure FM followed by $15{,}534$ mixed dual iMF with matched grids $(K{=}2, s_A{=}2)$ and $(K{=}4, s_A{=}5)$). For RoboTwin~2.0 (\cref{tab:pretrain}), all weights including the 80-D embodiment I/O heads transfer directly from pretraining and are fine-tuned on the 50-task clean dataset for $21{,}260$ steps ($8{,}504$ pure FM followed by $12{,}756$ mixed dual iMF, peak LR $1\times 10^{-4}$, I/O LR $1.5\times 10^{-4}$, with color jitter enabled).

\section{Detailed Benchmark Breakdowns}
\label{sec:suppl-breakdown}

\cref{tab:suppl-libero-suites} breaks down the pretrained Hi-AM performance from \cref{tab:pretrain} across the four LIBERO suites on both standard LIBERO ($2{,}000$ episodes; 500 per suite) and LIBERO-Plus ($10{,}030$ episodes), while \cref{tab:suppl-libero-plus-dims} details performance across all seven LIBERO-Plus OOD perturbation dimensions. For RoboTwin~2.0 (\cref{tab:pretrain}), all 50 bimanual tasks are evaluated over 10 trials per task on C2C ($500$ episodes) and 20 trials per task on C2R ($1{,}000$ episodes), with the official average computed as $(\text{C2C}+\text{C2R})/2$. Consistent with the overall metrics in \cref{tab:pretrain}, 2-NFE ($s_A{=}2$) closely matches or slightly surpasses 4-NFE ($s_A{=}5$) across suites and perturbation axes. Pretrained Hi-AM achieves over $86\%$ on Lighting ($96.06\%$), Background Textures ($93.68\%$), and Objects Layout ($86.89\%$), and over $82\%$ on Sensor Noise ($83.32\%$) and Language Instructions ($83.02\%$). Camera Viewpoints ($62.16\%$ / $61.79\%$) remain the most demanding axis, particularly under extreme horizontal rotations of $61^\circ\text{--}75^\circ$ ($24.56\%$ at 2-NFE and $25.88\%$ at 4-NFE), highlighting large-angle viewpoint invariance as a clear avenue for future improvement.

\begin{table*}[tb]
\centering
\footnotesize
\setlength{\tabcolsep}{4pt}
\renewcommand{\arraystretch}{0.98}
\begin{tabularx}{\textwidth}{l*{5}{>{\centering\arraybackslash}X}}
\toprule
 & \multicolumn{2}{c}{LIBERO Standard (\%)} & & \multicolumn{2}{c}{LIBERO-Plus (\%)} \\
\cmidrule(lr){2-3}\cmidrule(lr){5-6}
Task Suite & 2-NFE ($s{=}2$) & 4-NFE ($s{=}5$) & Episodes (Plus) & 2-NFE ($s{=}2$) & 4-NFE ($s{=}5$) \\
\midrule
LIBERO-Spatial & 98.00 & \textbf{98.40} & 2{,}402 & \textbf{92.46} & 91.59 \\
LIBERO-Object & \textbf{100.00} & 99.80 & 2{,}518 & \textbf{88.72} & 88.64 \\
LIBERO-Goal & \textbf{97.00} & 96.20 & 2{,}591 & \textbf{70.44} & 70.28 \\
LIBERO-Long & \textbf{97.20} & 96.80 & 2{,}519 & 77.85 & \textbf{78.25} \\
\midrule
\rowcolor{black!6}
\textbf{Overall} & \textbf{98.05} & 97.80 & 10{,}030 & \textbf{82.16} & 81.99 \\
\bottomrule
\end{tabularx}
\caption{\textbf{Per-suite breakdown of pretrained Hi-AM on LIBERO and LIBERO-Plus.} Success rates in \% across all four suites (500 episodes per suite on LIBERO; 10,030 total episodes on LIBERO-Plus).}
\label{tab:suppl-libero-suites}
\end{table*}

\begin{table}[htb]
\centering
\footnotesize
\setlength{\tabcolsep}{4pt}
\renewcommand{\arraystretch}{0.96}
\begin{tabularx}{\columnwidth}{Xccc}
\toprule
Perturbation Dimension & Episodes & 2-NFE & 4-NFE \\
\midrule
Light Conditions & 1{,}142 & \textbf{96.06} & \textbf{96.06} \\
Background Textures & 1{,}076 & \textbf{93.68} & 93.59 \\
Objects Layout & 1{,}525 & \textbf{86.89} & 86.62 \\
Sensor Noise & 1{,}601 & \textbf{83.32} & 82.82 \\
Language Instructions & 1{,}537 & \textbf{83.02} & 82.82 \\
Robot Initial States & 1{,}550 & 77.87 & \textbf{78.19} \\
Camera Viewpoints & 1{,}599 & \textbf{62.16} & 61.79 \\
\midrule
\rowcolor{black!6}
\textbf{Overall} & 10{,}030 & \textbf{82.16} & 81.99 \\
\bottomrule
\end{tabularx}
\caption{\textbf{Per-perturbation breakdown of pretrained Hi-AM on LIBERO-Plus.} Evaluated over all 10,030 perturbed episodes spanning seven OOD dimensions. Success rates in \%.}
\label{tab:suppl-libero-plus-dims}
\end{table}

\section{Architecture Details}
\label{sec:suppl-arch}

\subsection{Latents and 3D RoPE}
\label{sec:suppl-repr}

\paragraph{Semantic latent construction.}
Following RAE~\cite{zheng2025rae,singh2026raev2}, we construct per-patch semantic latents $z \in \mathbb{R}^{P \times C}$ ($C = 1024$; $P = 336$ on $224 \times 384$ humanoid frames) from a frozen DINOv3 ViT-L/16 encoder~\cite{simeoni2025dinov3}:
\begin{equation}
\bar{f} = \frac{1}{|\mathcal{S}|}\sum_{l \in \mathcal{S}} \mathrm{LN}\!\bigl(f^{(l)}\bigr), \quad
z_p = \frac{\bar{f}_p + g_{\text{global}} - \mu}{\max(\sigma, \varepsilon)},
\label{eq:suppl-rae}
\end{equation}
where $\mathcal{S} = \{11, 13, 15, 17, 19, 21, 23\}$ (0-indexed out of 24 blocks), $\mathrm{LN}$ is parameter-free per-token LayerNorm ($\varepsilon_{\text{LN}}=10^{-5}$), $g_{\text{global}} = \frac{1}{P}\sum_q \mathrm{LN}(f_q^{(23)})$, and $(\mu, \sigma)$ are per-channel training-set statistics ($\varepsilon=10^{-6}$). When $V > 1$ camera views are used, views are tiled horizontally into one $H_p \times (V W_p)$ grid.

\paragraph{Shared-axis 3D RoPE.}
Rather than using learned frame or view embeddings, we align video and action tokens on a single continuous control-step time axis via factorized 3D RoPE~\cite{su2024roformer} ($\theta = 10000$). Each attention head dimension $d_h$ is split into even bands $(d_t, d_y, d_x)$ with $d_y = d_x = \lfloor d_h / 3 \rfloor$ and $d_t = d_h - d_y - d_x$ (\eg, $(44, 42, 42)$ for $d_h = 128$). Visual tokens at frame offset $\tau \in \{0, \tau_1, \ldots, \tau_F\}$ and patch $(y, x)$ rotate by $(\tau, y, x)$; action tokens at step $k \in \{0, \ldots, H-1\}$ rotate along the shared time band $d_t$ at half-integer position $t_k = k + 0.5$ with unrotated spatial bands, so cross-expert attention directly encodes exact temporal offsets $|\tau - (k + 0.5)|$.

\paragraph{Alternative encoders in \cref{tab:ablation-repr}.}
In the two-view $224\times224$ representation ablation (\cref{tab:ablation-repr}, $14\times28$ grid, $P = 392$), the V-JEPA~2.1 ViT-L/16~\cite{murlabadia2026vjepa21} variant (\texttt{vjepa2\_1\_vitl\_dist\_vitG\_384.pt}) uses the final normalized block output ($392\times1024$), encoding the observed frame in image mode and the four future frames in video mode (tubelet size 2, giving RoPE timestamps $0, 16, 32$) under the same downstream architecture and iMF schedule. The Video-VAE baseline uses frozen causal Wan~2.2 VAE~\cite{wan2025} (\texttt{Wan2.2\_VAE.safetensors}) on nine horizontally concatenated $224\times448$ frames ($3\times14\times28\times48$, $2\times2$-packed to $98\times192$ tokens/step), trained with standard flow matching (DDT and iMF disabled) and evaluated with four video denoising steps as noted in \cref{tab:ablation-repr}.

\subsection{Backbone, Fusion, and Scorer}
\label{sec:suppl-backbone}

\cref{tab:suppl-arch} lists the dimensions and parameter counts of all modules. Because the action branch only reads video features through block 19 of 20, video block 20, the shallow, wide DDT velocity head~\cite{wang2025ddt}, and all pretraining spatial auxiliary heads (\cref{sec:suppl-pretrain}) are omitted at deployment, leaving $915.0\,\text{M}$ ($0.9\,\text{B}$) active parameters. Instruction embeddings are offline-cached from frozen UMT5-XXL~\cite{chung2023unimax} (max length 128); proprioception $s_n$ is linearly projected to a single 4096-D token appended to the cross-attention context. Inside visual self-attention, observed tokens attend only to the observed frame, while future tokens attend globally.

\begin{table}[htb]
\centering
\footnotesize
\setlength{\tabcolsep}{2.4pt}
\renewcommand{\arraystretch}{0.95}
\begin{tabularx}{\columnwidth}{Xrrrrr}
\toprule
Component & $L$ & $d$ & $h$ & FFN & Params \\
\midrule
\rowcolor{black!5}
\multicolumn{6}{l}{\emph{Active at deployment ($0.9\mathrm{B}$)}} \\
DINOv3-L (frozen)~\cite{simeoni2025dinov3} & 24 & 1024 & 16 & 4096 & 303.154 \\
Proprio.\ proj.\ ($d_{\text{state}}{\to}4096$) & 1 & 4096 & -- & -- & 0.037$^\ast$ \\
Video DiT (blocks 1--19) & 19 & 1152 & 9 & 4608 & 420.990 \\
Action DiT (incl.\ readout) & 20 & 768 & 6/9 & 3072 & 183.130$^\ast$ \\
KV cache fusion (7 sites) & -- & -- & -- & -- & $<0.001$ \\
Token scorers (7 sites) & -- & 128 & -- & -- & 7.736 \\
\rowcolor{black!6}
\textbf{Total at inference} & & & & & \textbf{915.047} \\
\midrule
\rowcolor{black!5}
\multicolumn{6}{l}{\emph{Training-only (omitted at deployment)}} \\
Video DiT (block 20) & 1 & 1152 & 9 & 4608 & 21.262 \\
DDT velocity head~\cite{wang2025ddt} & 2 & 2048 & 16 & 5461 & 166.019 \\
\rowcolor{black!6}
\textbf{Total during training} & & & & & \textbf{1102.329} \\
\bottomrule
\end{tabularx}
\caption{\textbf{Architecture and parameter breakdown (M).} $L$: depth, $d$: hidden width, $h$: attention heads (6 in 13 action-only blocks, 9 in 7 joint-attention blocks). Video block 20, the DDT head, and pretraining spatial heads are omitted at deployment; offline-cached UMT5-XXL text embeddings are excluded from both totals. $^\ast$Task-specific state/action projections vary by $<0.25$\,M across embodiments without changing the 0.9B footprint.}
\label{tab:suppl-arch}
\end{table}

\paragraph{Sparse depth-wise KV cache fusion.}
The action branch interacts with the video backbone at seven one-based block depths $\mathcal{G} = \{1, 4, 7, 10, 13, 16, 19\}$ (\cref{fig:overview}a)~\cite{zhao2026fasterwam}. For each site $g_i \in \mathcal{G}$ with window $I_i = \{g_{i-1}+1, \ldots, g_i\}$ ($g_0 = 0$), learned per-block softmax weights $\alpha_{i,b}$ fuse video keys and values across depth:
\[
  K_i^V = \sum_{b \in I_i} \alpha_{i,b} K_b^V, \qquad
  V_i^V = \sum_{b \in I_i} \alpha_{i,b} V_b^V,
\]
combining block 1 alone at site 1 and three consecutive blocks at each subsequent site into the shared cache $\mathcal{C}_n$.

\paragraph{Action-centric token scorer (\cref{sec:scoring}).}
At each of the seven sites, LayerNormed fused visual values are projected from $1152 \to d_s = 128$ to form $d_j$, while $s_n$ and the 256-D sinusoidal embedding of $t_A$ are projected to 128-D vectors $(e_s, e_t)$. The global path $f_g$ computes FiLM~\cite{perez2018film} parameters $(\gamma, \eta)$ from mean-pooled language $e_\ell \in \mathbb{R}^{128}$ and $(e_s, e_t)$, followed by GELU and a 2-layer 128-D GELU MLP. The local path $f_l$ retrieves $c_j \in \mathbb{R}^{128}$ via single-head cross-attention from $d_j$ to instruction tokens (K/V projections shared across sites) and scores $[d_j; c_j; d_j\odot c_j; b_j; e_s; e_t] \in \mathbb{R}^{641}$ with a 2-layer 128-D GELU MLP. Both output layers are zero-initialized so $m_j = 1 + \beta\tanh(f_{g,j} + f_{l,j}) = 1$ initially ($\beta = 0.75$), and $\log m_j$ is added to visual key logits before softmax. A fixed $4\times4$ anchor grid per view (rows $\{0,4,9,13\}$ and cols $\{0,8,15,23\}$ on $14\times24$; $\{0,4,9,13\}$ on both axes for $14\times14$) is pinned at $m_j = 1$.

\section{Failures and Limitations}
\label{sec:suppl-limitations}

\paragraph{Real-world failure analysis.}
Hi-AM failed in 6 of 40 real-world WBC trials (\cref{tab:real}), with 2 failures in \emph{WalkManip}, 1 in \emph{MultiObjPick}, 1 in \emph{WalkPlace}, and 2 in \emph{BendPick}. Qualitative inspection reveals two recurring modes. \emph{Viewpoint sensitivity.} Changes in head pitch, yaw, or body approach angle relative to the training trajectories occasionally caused brief hesitation or misaligned reaches during walking turns (\emph{WalkManip}, \emph{WalkPlace}) and deep torso bending (\emph{BendPick}). \emph{Depth estimation.} During contact-rich phases, misjudging the depth of low-profile objects (\emph{MultiObjPick}) or the height of a deformable bag while bending (\emph{BendPick}) occasionally led to partial grasp misses or slight base stopping offsets. Both modes are consistent with the limited viewpoint coverage and 3D diversity of 200 monocular demonstrations per task recorded from a single egocentric head camera.

\paragraph{Limitations and future directions.}
First, while multi-source embodied pretraining substantially expands OOD robustness on tabletop and bimanual manipulation (\cref{sec:pretrain-exp}), extreme camera-viewpoint shifts ($61^\circ\text{--}75^\circ$ in LIBERO-Plus, \cref{sec:suppl-breakdown}) and tightly coupled bimanual coordination under heavy clutter in RoboTwin~2.0 C2R remain challenging. Extending pretraining with explicit multi-view geometric consistency and incorporating whole-body humanoid locomotion corpora (which could narrow the remaining gap to heavily pretrained VLAs on long-distance SIMPLE locomotion tasks, \cref{sec:humanoid-sim}) are promising directions.

Moreover, on Jetson~Thor, reducing action denoising from $K=4$ to $K=2$ halves Action DiT latency ($46.21\to23.06\,\text{ms}$), leaving the single-pass Video DiT ($77.30\,\text{ms}$, $67.4\%$ at $K=2$) as the main bottleneck (\cref{tab:suppl-latency}); lighter video backbones or sparser fusion sites could further raise replanning frequency. Finally, predicting dynamics solely in semantic space means photorealistic video rendering would require an external decoder.

\end{document}